%% file: main.tex
\documentclass[10pt]{article}
\usepackage{evimap_style}
\pdfmapline{+optimistic < assets/Optimistic.ttf <T1-WGL4.enc}
\DeclareFontFamily{T1}{optimistic}{}
\DeclareFontShape{T1}{optimistic}{m}{n}{<-> s * [0.88] assets/optimistic}{}
\DeclareFontShape{T1}{optimistic}{b}{n}{<-> s * [0.88] assets/optimistic}{}

\DisableLigatures{family=optimistic}

\theoremstyle{plain}
\newtheorem{theorem}{Theorem}[section]
\newtheorem{proposition}[theorem]{Proposition}

\newtheorem{corollary}[theorem]{Corollary}
\theoremstyle{definition}

\newtheorem{assumption}[theorem]{Assumption}
\theoremstyle{remark}

\lstdefinestyle{promptstyle}{basicstyle=\ttfamily\small,backgroundcolor=\color{backcolour},breaklines=true,breakatwhitespace=true,numbers=none,numbersep=5pt,numberstyle=\tiny\color{codegray},frame=tb,rulecolor=\color{black},keepspaces=true,columns=fullflexible,showstringspaces=false,moredelim=[s][\bfseries]{**}{**},moredelim=[l][\bfseries]{\#\#}}
\definecolor{codegray}{rgb}{0.5,0.5,0.5}
\definecolor{backcolour}{rgb}{0.98,0.98,0.98}

\begin{document}
\sloppy
\makearxivtitle
\begingroup
\renewcommand{\thefootnote}{}
\footnotetext{\fontsize{8}{9.5}\selectfont\textsuperscript{*}Equal contribution.\enspace\textsuperscript{+}Correspondence to: Zhijun Gao (\texttt{gaozhijun@pku.edu.cn}).}
\endgroup
\input{body.tex}
{\small\bibliographystyle{acl_natbib}\bibliography{references}}
\newpage
\appendix
\input{appendix.tex}
\end{document}

%% file: body.tex
\section{Introduction}
\label{sec:intro}

In recursive self-improvement (RSI), a language model can revise an agent's \emph{harness}---the prompts, tools, and control logic that govern its actions~\citep{lee2026meta,xia2026rrsiregularizedrecursiveselfimprovement,wang2026verse}. Each edit informs the next proposal. When an agent first solves a task after an edit, what should the optimizer record?

Suppose an agent retrieves the wrong report. The proposer revises the search instructions, and the agent finds the answer. Crediting the edit in a diary could encourage its reuse. Yet the original instructions might have worked on a second attempt~\citep{yao2024tau,pmlr-v306-rabanser26a}. A trace shows how the agent found the answer~\citep{lee2026meta}, and a rerun tests whether it succeeds again~\citep{wang2026verse}. Neither reveals how often the original harness would succeed.

Suppose the proposer keeps this edit. The following round starts from the revised instructions, and the diary reports them as effective. The proposer therefore makes a further edit that extends these instructions, since they carry an apparent fix. A failure that keeps recurring across runs draws fewer proposals, because the diary already shows it as resolved. But if the original instructions sometimes succeed, a round goes to an unhelpful edit, and a false belief passes to the rounds that follow. Each later edit that builds on it compounds the error.

\begin{figure}[t]
    \centering
    \includegraphics[width=0.62\linewidth]{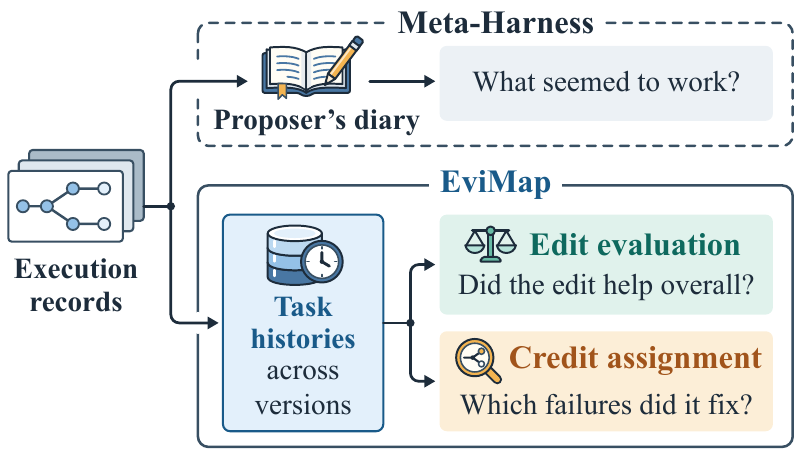}
    \caption{\textbf{How an optimizer remembers an edit.}
    The diary records the proposer's account of what worked.
    \evimapname uses task histories to assess the overall gain of an edit and to verify individual fixes separately.}
    \label{fig:concept}
\end{figure}

We retest 63 apparent fixes from edits retained on OfficeQA Full~\citep{opsahlong2026officeqaproenterprisebenchmark}. Each case pairs an edit with a question that the original harness (the \emph{parent}) missed and the edited harness answered correctly. We run each version six more times per case. In 23 cases, all prior attempts had failed. Table~\ref{tab:retests} shows that the mean pass rate in this group rises from 31.9\% to 50.0\%, yet the edit wins only 12 of the 23 comparisons.

Should the optimizer keep an edit? Which failures did the edit resolve? We introduce \textbf{\evimapname}, a shared memory that uses task histories to answer these questions separately (Figure~\ref{fig:concept}). If the agent has solved a task before, another success can contribute to the overall gain without establishing that the edit fixed the problem.

Does the proposer benefit from the histories the evaluator already uses? In Section~\ref{sec:isolation}, we compare a diary, an edit ledger, and the evidence map under identical evaluation rules.

We make three contributions.\nopagebreak

\begin{itemize}[leftmargin=*,itemsep=0pt,topsep=2pt]
    \item We introduce a shared memory for proposing and evaluating harness edits. It links runs to edits and distinguishes overall gains from repeatable changes on individual tasks.
    \item We show that averaging the scores from the first run and a fresh rerun halves selection bias under our screening assumptions. Across tasks, a second success can favor questions the parent often solves. We bound the risk of false credit in terms of how much the history underestimates the parent's success rate.
    \item We compare \evimapname with five optimizers on three benchmarks. It leads both question answering benchmarks in mean accuracy. With evaluation rules fixed on OfficeQA, the lowest score with the map and its guidance exceeds the highest score with the diary.
\end{itemize}

\section{Related Work}
\label{sec:related}

\paragraph{Harness optimization and edit verification.} Automated search can optimize prompts~\citep{zhou2022large,yang2024large,pmlr-v235-fernando24a,ICLR2026_0e9e708b}, agent designs and workflows~\citep{hu2025automated,ICLR2025_5492ecbc}, or entire harnesses~\citep{lee2026meta,lin2026agenticharnessengineeringobservabilitydriven}. Execution traces can help localize errors~\citep{wang2026deepresearchagentswrongspanlevel} and guide revisions to a program~\citep{cheng2024trace}. HarnessCompass optimizes individual harness components before combining them~\citep{zhang2026harnesscompassguidingautomaticharness}.

An edit can raise the overall score while leaving the original failures unresolved. HarnessBank compares a candidate with its parent using paired score differences on sampled tasks~\citep{luo2026harnessbank}. AHE checks predicted fixes against outcomes in the next round~\citep{lin2026agenticharnessengineeringobservabilitydriven}, whereas VERSE lets the optimizer replay failures before submission~\citep{wang2026verse}. \evimapname uses past success rates both to select screening tasks and to score the resulting~outcomes.

\paragraph{Agent memory and credit assignment.} Self-Refine iteratively revises an output using self-feedback~\citep{selfrefine2023}, whereas Reflexion stores verbal reflections for later trials~\citep{shinn2023reflexion}. Agents can also distill experience~\citep{zhao2024expel,cheng2026mem2evolve} or build libraries of reusable skills~\citep{wang2023voyager,zheng2025skillweaverwebagentsselfimprove}. Errors in stored rules can recur in later decisions~\citep{wang2026more}. When choosing from a fixed set of edits, proposers sometimes repeat a rejected edit even when they can see the earlier decision~\citep{chen2026visible}.

Meta-Harness exposes the source code, scores, and execution traces of previous candidates~\citep{lee2026meta}. RRSI records edits and their effects on performance and cost~\citep{xia2026rrsiregularizedrecursiveselfimprovement}. The Causal Improvement Graph links evidence, hypotheses, interventions, and outcomes~\citep{zhang2026causal}. \evimapname tracks which changes persist across repeated runs. The proposer can inspect apparent fixes and regressions alongside earlier attempts on the same task.

\section{Harness Optimization with EviMap}
\label{sec:method}

\begin{figure}[t]
\centering
\includegraphics[width=\linewidth]{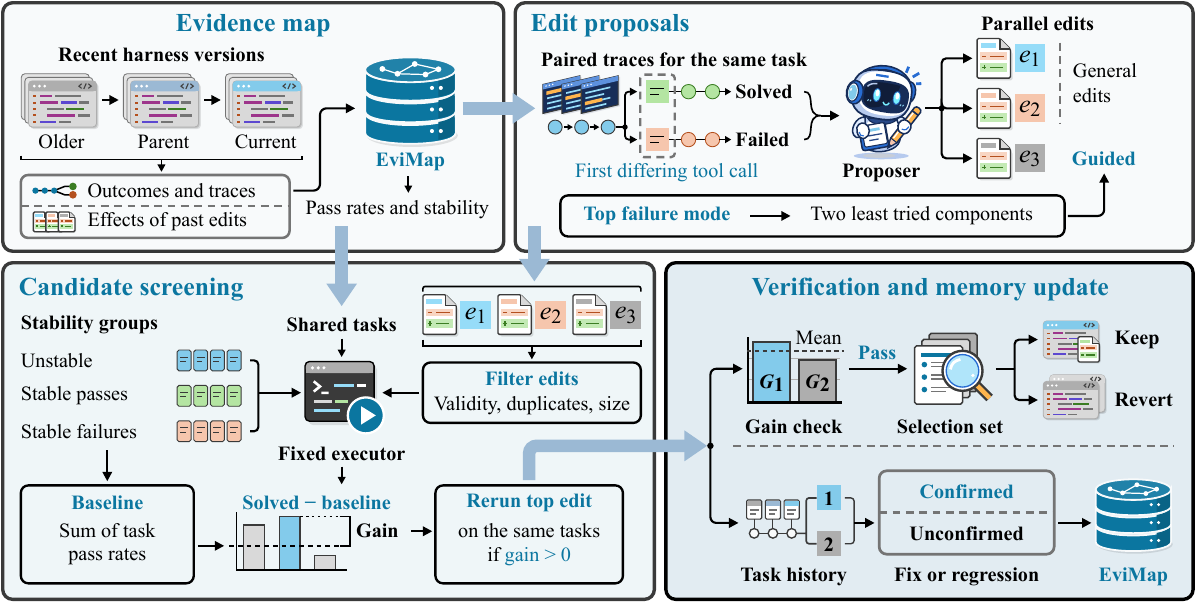}
\caption{\textbf{Overview of \evimapname.} Task histories guide edit proposals and candidate screening. The two branches on the right use the same pair of runs to assess the overall gain of an edit and to verify individual fixes and regressions.}
\label{fig:method}
\end{figure}

We keep the executor fixed. In each of $T$ rounds, a language model (the \emph{proposer}) drafts edits to the current harness $h_t$. As shown in Figure~\ref{fig:method} and Algorithm~\ref{alg:evimap}, \evimapname estimates how many tasks the agent would solve without an edit and compares that estimate with the number it solves after the edit. For individual fixes and regressions, it checks whether repeated runs with the edit consistently reverse earlier outcomes.

\subsection{The evidence map}
\label{sec:diagnosis}

At proposal time, $\mathcal M_t=(\mathcal H_t,\mathcal L_t)$ stores the history of each task $i$ and a record of each evaluated edit $e$,
\begin{equation}
\begin{aligned}
    \mathcal{H}_t(i) &= \big[(v_{ij},y_{ij},\tau_{ij})\big]_{j\in R_{it}},\\
    \mathcal{L}_t(e) &= (C_e,T_e,\mathbf{q}_{et},\mathbf{A}_{et}).
\end{aligned}
\label{eq:evimap-memory}
\end{equation}
For task $i$, $R_{it}$ lists all runs in chronological order, including repeats. Each entry records the harness version $v_{ij}$, success indicator $y_{ij}$, and trace $\tau_{ij}$.

Let $\mathcal C$ denote the editable component categories. We group Markdown files together and classify code hooks by function. For each edit $e$, we record the categories changed ($C_e\subseteq\mathcal C$), failure modes named ($T_e$), scores $\mathbf q_{et}$, and counts $\mathbf A_{et}$ of confirmed and unconfirmed changes. We group fixes by the original failure mode and regressions by the new one. The counts exclude proposer notes.

We evaluate $h_1$ on separate evidence and selection sets, $\mathcal E$ and $\mathcal V$. Each round starts with a fresh run of $h_t$ on $\mathcal E$. We pool runs across $\mathcal W_t$, which contains $h_t$ and up to two ancestors. For $v\in\mathcal W_t$, $J_{it}(v)$ indexes full evaluations and targeted reruns. For edits retained unchanged, we include the second screening outcome. Since the first helped select the winner, we keep only its trace.

We count $k_{it}$ successes in $n_{it}=|J_{it}|$ runs,
\begin{equation}
    J_{it}=\bigcup_{v\in\mathcal{W}_t}J_{it}(v),\qquad
    k_{it}=\sum_{j\in J_{it}}y_{ij}.
\label{eq:evimap-pool}
\end{equation}
We approximate pooled runs by independent Bernoulli trials with a common success rate $\theta_{it}$. Under the Jeffreys prior $\operatorname{Beta}(1/2,1/2)$~\citep{jeffreys1946invariant}, the posterior mean is
\begin{equation}
    p_{it}=\mathbb{E}[\theta_{it}\mid k_{it},n_{it}]
           =\frac{k_{it}+1/2}{n_{it}+1}.
    \label{eq:evimap-rate}
\end{equation}
For $n_{it}>0$, a task is a \emph{stable pass} if $k_{it}=n_{it}$, a \emph{stable failure} if $k_{it}=0$, and \emph{unstable} otherwise. One observation suffices for sampling.

\subsection{Generating candidate edits}
\label{sec:proposal}

For each unstable task, we seek one success and one failure on $h_t$. If either is missing, we prioritize tasks with $p_{it}$ closest to $0.5$ for reruns and update the estimates and stability groups. We mark any traces from the parent harness.

For each pair, we highlight the first tool call at which the two runs diverge. The proposer draws on these paired traces from $\mathcal H_t$ and a summary of $\mathcal L_t$ to draft three edits in parallel.

We guide the third edit by grouping tasks by their latest failure on $h_t$ or, if none, on the parent. We omit tasks with no failures on either version. For each mode $m$ (wrong answer, timeout, or termination without an answer), we estimate the number of failures among tasks $\mathcal I_{mt}$ as
\begin{equation}
    D_t(m)=\sum_{i\in\mathcal{I}_{mt}}(1-p_{it}).
    \label{eq:evimap-gap}
\end{equation}
We target $m^*\in\arg\max_m D_t(m)$.

Let $\mathcal P_t$ contain all previously evaluated edits, and let $F_{et}(m)$ count confirmed fixes of mode $m$ in $\mathbf A_{et}$. An edit counts as an attempt on $m$ if it names $m$ or has a confirmed fix of that type. The number of attempts involving component $c$ is
\begin{equation}
    N_t(c,m)=\sum_{\substack{e\in\mathcal{P}_t\\c\in C_e}}
    \mathbf{1}\{m\in T_e\ \lor\ F_{et}(m)>0\}.
    \label{eq:evimap-attempts}
\end{equation}
Each edit counts once per pair $(c,m)$. For $e_3$, the proposer can target $m^*$ through either of the two components in $\mathcal C$ with the fewest prior attempts,
\begin{equation}
    U_t\in\arg\min_{\substack{U\subseteq\mathcal{C}\\ |U|=2}}
    \sum_{c\in U} N_t(c,m^*).
    \label{eq:evimap-explore}
\end{equation}
\begin{algorithm}[t]
\caption{Harness optimization with EviMap}
\label{alg:evimap}
\small
\noindent\textbf{Input}\enspace Initial harness $h_1$, sets $\mathcal E,\mathcal V$, and $T$ rounds\par
\begin{algorithmic}[1]
\STATE Evaluate $h_1$ on $\mathcal E,\mathcal V$. Set best gate result $z^*\gets\varnothing$
\FOR{$t=1,\ldots,T$}
    \item[] \textit{Update the evidence map}
    \STATE Run $h_t$ on $\mathcal E$ and estimate $p_{it}$ using~\eqref{eq:evimap-rate}
    \STATE Rerun selected unstable tasks with no pair on $h_t$
    \STATE Update $\mathcal M_t$ and revise credit for past edits
    \STATE Recompute $p_{it}$ and the stability groups
    \smallskip\item[] \textit{Generate candidate edits}
    \STATE Pair traces and find the first differing tool call
    \STATE $m^*\gets\arg\max_m D_t(m)$
    \STATE $U_t\gets$ the two components tried least often for $m^*$
    \STATE Draft $e_1,e_2,e_3$ from $\mathcal M_t$, guiding $e_3$ with $(m^*,U_t)$
    \smallskip\item[] \textit{Evaluate edits and assign credit}
    \STATE Sample a shared set $S_t$ from the stability groups
    \STATE Compute $G_1(e)$ on $S_t$ for each eligible $e$ via~\eqref{eq:evimap-gain}
    \STATE $h_{t+1}\gets h_t,\quad \Delta_t\gets\varnothing$
    \IF{some eligible $e$ has $G_1(e)>0$}
        \STATE $e^*\gets\arg\max_e G_1(e)$
        \STATE Rerun $e^*$ on $S_t$ with $p_{it}$ fixed to get $G_2$
        \STATE $\Delta_t\gets$ confirmed changes on stable tasks~\eqref{eq:evimap-credit}
        \IF{$e^*$ passes~\eqref{eq:evimap-confirm} and yields a runnable $h'$}
            \STATE Evaluate $h'$ on $\mathcal V$ against parent $h_t$
            \IF{joint coverage is at least $80\%$}
                \STATE Recheck changed tasks under $h'$
                \STATE $z\gets$ corrected pass rate and count
                \IF{$z^*=\varnothing$ or $z$ is within tolerance of $z^*$}
                    \STATE $h_{t+1}\gets h'$
                    \STATE Update $z^*$ if unset or rate increases
                \ENDIF
            \ENDIF
        \ENDIF
    \ENDIF
    \STATE Log all screened edits, their runs, and $\Delta_t$
\ENDFOR
\STATE \textbf{if} only $h_1$ is eligible \textbf{then return} $h_1$
\STATE Rank $h_1$ and eligible versions by passes on $\mathcal V$
\STATE Retest the top two on $\mathcal V$. Ties favor later versions
\STATE \textbf{return} the version with the higher mean pass count
\end{algorithmic}
\end{algorithm}

\subsection{Edit evaluation and credit assignment}
\label{sec:select}

We screen all distinct, valid edits that meet the size limit on the same set $S_t\subseteq\mathcal E$, sampled from all three groups. Stable passes help detect regressions, stable failures help identify fixes, and unstable tasks capture variation across runs.

For run $r$, let $S_t^{(r)}(e)$ index valid binary outcomes $s_{it}^{(r)}(e)$ after retries. The gain is
\begin{equation}
    G_r(e)=\sum_{i\in S_t^{(r)}(e)}\bigl(s_{it}^{(r)}(e)-p_{it}\bigr).
    \label{eq:evimap-gain}
\end{equation}
When all edits have valid results on the same tasks, ranking by gain is equivalent to ranking by the number of tasks solved. Ties favor fewer failures on stable passes, then the earlier proposal.

If the highest gain is nonpositive, we keep $h_t$. Otherwise, we rerun the leader $e^*$ with $S_t$ and $p_{it}$ fixed. Our heuristic threshold is half the standard deviation of the success count under independent Bernoulli trials. Writing $G_r=G_r(e^*)$, we require
\begin{equation}
\begin{aligned}
    G_2 &> 0,\qquad \bar G=\frac{G_1+G_2}{2}\geq\frac{\sigma_t}{2},\\
    \sigma_t^2 &= \sum_{i\in S_t}p_{it}(1-p_{it}).
\end{aligned}
\label{eq:evimap-confirm}
\end{equation}

We assess credit even if $e^*$ fails~\eqref{eq:evimap-confirm}. Let $b_{it}$ denote the first outcome on $h_t$ this round and $s_{it}^{(r)}=s_{it}^{(r)}(e^*)$. Credit requires valid results for the parent and both runs of the edit. At least two prior outcomes must be available, all must agree with $b_{it}$, and both runs must reverse it. The set of confirmed changes is
\begin{equation}
\Delta_t=\left\{i\in S_t\,\middle|\,
\begin{aligned}
 &n_{it}\geq 2,\quad k_{it}=n_{it}b_{it},\\
 &s_{it}^{(1)}=s_{it}^{(2)}=1-b_{it}
\end{aligned}
\right\}.
\label{eq:evimap-credit}
\end{equation}
Each $i\in\Delta_t$ is a fix if $b_{it}=0$ and a regression otherwise. Without a rerun, $\Delta_t=\varnothing$.

Each success on an unstable task adds $1-p_{it}$ to the gain but never enters $\Delta_t$.

If $e^*$ passes~\eqref{eq:evimap-confirm}, we compare the edited harness $h'$ with $h_t$ on $\mathcal V$. We require valid results for both on at least 80\% of tasks. Where they disagree, we rerun $h'$ and restore the parent's result unless the change recurs. The gate accepts the first eligible edit and records its corrected pass rate and count in $z^*$. A higher rate updates both. We reject an edit if its rate trails the best by more than three percentage points and the counts differ by at least three. As detailed in Appendix~\ref{app:impl}, rejection preserves the current parent, which may differ from the best version.

We log all screened edits, using $\Delta_t$ for screening counts $\mathbf A_e^S$. Before each proposal round we append new runs $X_{it}$, including the latest evidence run,
\begin{equation}
\begin{aligned}
\mathcal{H}_t(i)&=\mathcal{H}_{t-1}(i)\mathbin{\Vert} X_{it},\\
\mathbf{A}_{et}&=
\begin{cases}
\mathbf{A}_e^{\mathcal{E}} & \text{if available by round }t,\\
\mathbf{A}_e^S & \text{otherwise}.
\end{cases}
\end{aligned}
\label{eq:evimap-update}
\end{equation}
For $\mathbf A_e^{\mathcal E}$, we compare the retained version's first full evaluation with its parent's latest one. Only changes that recur on a targeted rerun enter the confirmed counts in~\eqref{eq:evimap-attempts}.

We rank $h_1$ and eligible versions by passes on $\mathcal V$, retest the top two, and select the one with the higher mean pass count. Ties favor later versions. If only $h_1$ qualifies, it wins by default.

\subsection{Selection bias and credit assignment}
\label{sec:theory}

The first run selects the leader and contributes to its score. We analyze screening before acceptance. Following Appendix~\ref{app:rerun-theory}, we fix the history, $S_t$, and the $K$ eligible edits and assume complete outcomes and a fresh rerun.

\begin{proposition}[Selection bias]
\label{prop:gain}
For fixed $e$, let $\mu(e)=\mathbb E[G_1(e)]$. For the rerun event $R$ with $\Pr(R)>0$, set $B=\mathbb E[G_1-\mu(e^*)\mid R]$. Then
\begin{equation}
\mathbb E[\bar G-\mu(e^*)\mid R]=B/2\geq0.
\label{eq:evimap-excess}
\end{equation}
\end{proposition}

Averaging halves selection bias but leaves the baseline error unchanged. For a stable failure $i\in S_t$ with $n_{it}\geq2$, let $C_i=\{i\in\Delta_t\}$ denote the event that~\eqref{eq:evimap-credit} credits the edit with fixing task~$i$.

\begin{proposition}[False credit]
\label{prop:credit}
If all $K$ edits preserve the parent's success probability $\pi_i^0$ on $i$, then
\begin{equation}
\Pr(C_i)\leq\min\{\pi_i^0,K(\pi_i^0)^2\}.
\label{eq:evimap-false}
\end{equation}
\end{proposition}

Proposition~\ref{prop:credit} assumes all edits match the parent on task $i$. If only some edits help, does a second success favor them? Let $A_i$ denote the event that the leader solves $i$ on its first run and proceeds to a rerun. Its success probability is $P_i=\pi_i(e^*)$ and its true gain is $D_i=P_i-\pi_i^0$.

\begin{corollary}[Reliability of fixes]
\label{cor:reliability}
For $N_i=\{D_i\leq0\}$ and $\Pr(C_i)>0$,
\begin{equation}
\Pr(N_i\mid C_i)\leq\Pr(N_i\mid A_i),
\label{eq:evimap-reliability}
\end{equation}
strictly if $0<\Pr(N_i\mid A_i)<1$. Moreover,
\begin{equation}
\mathbb E[D_i\mid C_i]-\mathbb E[D_i\mid A_i]
=\frac{\operatorname{Var}(P_i\mid A_i)}{\mathbb E[P_i\mid A_i]}.
\label{eq:evimap-variance}
\end{equation}
\end{corollary}

Across tasks, confirmation can favor questions the parent often solves. Draw a task $I$ independently of screening, using fixed weights over stable failures in $S_t$ with at least two observations. Set $A=A_I$, $C=C_I$, $P=P_I$, $Q=\pi_I^0$, $D=P-Q$, and $\rho=\Pr(C\mid A)>0$.

\begin{proposition}[Confirmation across tasks]
\label{prop:across}
The change in mean gain satisfies
\begin{equation}
\begin{aligned}
&\rho\bigl(\mathbb E[D\mid C]-\mathbb E[D\mid A]\bigr)\\
&\quad=\operatorname{Var}(P\mid A)-\operatorname{Cov}(P,Q\mid A).
\end{aligned}
\label{eq:pooled-gain}
\end{equation}
\end{proposition}

If the covariance exceeds the variance, the mean gain falls. Appendix~\ref{app:across} illustrates this reversal with two tasks that have identical failure histories.

\begin{corollary}[Historical evidence]
\label{cor:history}
Let $\epsilon\geq0$ bound how much the history can underestimate the parent's success rate, so $Q\leq p_{It}+\epsilon$ on every eligible task. For $N=\{D\leq0\}$,
\begin{equation}
\Pr(N\mid C)\leq
\frac{1/6+\epsilon}{\rho}\Pr(N\mid A).
\label{eq:history-risk}
\end{equation}
\end{corollary}

With $n_{It}\geq2$ and $k_{It}=0$ in~\eqref{eq:evimap-credit}, the historical estimate in~\eqref{eq:evimap-rate} is at most $1/6$. If $\rho>1/6+\epsilon$, confirmation reduces any positive risk of false credit. Appendix~\ref{app:history-risk} gives a separate condition for the mean gain to increase.

\section{Experiments}
\label{sec:exp}

\begin{table}[t]
\centering
\newcommand{\evAcc}[2]{#1{\scriptsize\textcolor{black!74}{\,$\pm$\,#2}}}
\newcommand{\evHi}{\cellcolor{oursTint}}
\caption{\textbf{Test accuracy across three benchmarks.} Each search score averages three test runs. We report the mean and sample standard deviation across searches. Gain is the difference from No Search in percentage points.}
\label{tab:main}
\begin{tabularx}{\linewidth}{lcl*{4}{Y}c}
\toprule
\rowcolor{ArxivTableHead}
& & & \multicolumn{4}{c}{\textbf{Test accuracy (\%)}} & \\
\noalign{\vskip-\cmidrulewidth}\cmidrule(lr){4-7}
\rowcolor{ArxivTableHead}
\multirow{-2}{*}{\textbf{Test set}} &
\multirow{-2}{*}{\textbf{No Search (\%)}} &
\multirow{-2}{*}{\textbf{Optimizer}} &
Search 1 & Search 2 & Search 3 & Mean $\pm$ SD &
\multirow{-2}{*}{\textbf{Gain (pp)}} \\
\midrule
\multirow{6}{*}{OfficeQA} & \multirow{6}{*}{54.9}
& Meta-Harness & 57.2 & 61.3 & 56.9 & \evAcc{58.5}{2.4} & $+$3.6 \\
& & Edit ledger & 62.0 & 60.6 & 60.6 & \evAcc{61.1}{0.8} & $+$6.2 \\
& & AFlow & 60.3 & 59.6 & 62.3 & \evAcc{60.7}{1.4} & $+$5.8 \\
& & GEPA & 66.7 & 60.6 & 61.3 & \evAcc{62.9}{3.3} & $+$8.0 \\
& & Reflexion & 55.2 & 59.3 & 58.9 & \evAcc{57.8}{2.2} & $+$2.9 \\
& & \evHi\textbf{\evimapname} (ours) & \evHi 64.3 & \evHi 64.7 & \evHi 65.3 & \evHi\evAcc{\textbf{64.8}}{0.5} & \evHi $+$9.9 \\
\midrule
\multirow{6}{*}{BrowseComp-Plus} & \multirow{6}{*}{22.0}
& Meta-Harness & 32.5 & 35.7 & 31.2 & \evAcc{33.1}{2.3} & $+$11.1 \\
& & Edit ledger & 44.5 & 34.5 & 39.7 & \evAcc{39.6}{5.0} & $+$17.6 \\
& & AFlow & 35.3 & 37.0 & 38.8 & \evAcc{37.1}{1.8} & $+$15.1 \\
& & GEPA & 36.0 & 34.2 & 36.7 & \evAcc{35.6}{1.3} & $+$13.6 \\
& & Reflexion & 21.5 & 31.7 & 32.7 & \evAcc{28.6}{6.2} & $+$6.6 \\
& & \evHi\textbf{\evimapname} (ours) & \evHi 46.2 & \evHi 38.8 & \evHi 40.2 & \evHi\evAcc{\textbf{41.7}}{3.9} & \evHi $+$19.7 \\
\midrule
\multirow{6}{*}{AppWorld Challenge} & \multirow{6}{*}{85.8}
& Meta-Harness & 88.0 & 86.5 & 88.0 & \evAcc{87.5}{0.9} & $+$1.7 \\
& & Edit ledger & 86.9 & 91.1 & 87.4 & \evAcc{88.5}{2.3} & $+$2.7 \\
& & AFlow & 82.6 & 90.2 & 85.9 & \evAcc{86.3}{3.8} & $+$0.5 \\
& & GEPA & 86.7 & 87.7 & 89.1 & \evAcc{87.8}{1.2} & $+$2.0 \\
& & Reflexion & 86.5 & 87.8 & 87.0 & \evAcc{87.1}{0.6} & $+$1.3 \\
& & \evHi\textbf{\evimapname} (ours) & \evHi 86.9 & \evHi 89.8 & \evHi 89.3 & \evHi\evAcc{\textbf{88.7}}{1.6} & \evHi $+$2.9 \\
\midrule
\multirow{6}{*}{AppWorld Normal} & \multirow{6}{*}{\textbf{96.2}}
& Meta-Harness & 94.3 & 96.4 & 90.1 & \evAcc{93.6}{3.2} & $-$2.6 \\
& & Edit ledger & 93.5 & 93.3 & 92.9 & \evAcc{93.2}{0.3} & $-$3.0 \\
& & AFlow & 91.3 & 93.5 & 92.5 & \evAcc{92.4}{1.1} & $-$3.8 \\
& & GEPA & 95.8 & 95.2 & 96.2 & \evAcc{95.8}{0.5} & $-$0.5 \\
& & Reflexion & 96.0 & 96.4 & 95.8 & \evAcc{96.1}{0.3} & $-$0.1 \\
& & \evHi\textbf{\evimapname} (ours) & \evHi 91.9 & \evHi 94.4 & \evHi 95.4 & \evHi\evAcc{93.9}{1.8} & \evHi $-$2.3 \\
\bottomrule
\end{tabularx}
\end{table}

\subsection{Experimental Setup}
\label{sec:setup}

\paragraph{Tasks.}
OfficeQA Full~\citep{opsahlong2026officeqaproenterprisebenchmark} contains 246 questions about Treasury Bulletins, including the 133 in OfficeQA Pro. We use the HarnessOpt-Bench split~\citep{ursekar2026harnessopt}. BrowseComp-Plus~\citep{chen-etal-2026-browsecomp} requires retrieval from roughly 100,000 documents. On AppWorld~\citep{trivedi2024appworld}, we optimize on Challenge and evaluate the selected harness on both Challenge and Normal (Appendix~\ref{app:tasks}).

\paragraph{Baselines.}
All optimizers start from the same harness (No Search) in VERSE~\citep{wang2026verse}. Meta-Harness~\citep{lee2026meta} keeps a diary and accepts each valid winner. Edit ledger adds a record adapted from RRSI~\citep{xia2026rrsiregularizedrecursiveselfimprovement} and a tolerance gate. We also adapt the search procedures of AFlow~\citep{ICLR2025_5492ecbc} and GEPA~\citep{ICLR2026_0e9e708b} and the reflection mechanism of Reflexion~\citep{shinn2023reflexion}.

\paragraph{Protocol.}
We keep the 27B executor fixed in thinking mode and use a separate model to propose edits. Meta-Harness, Edit ledger, and \evimapname each propose up to three edits per round for 12 rounds. We base the episode budgets for AFlow and GEPA on \evimapname's mean episode count. Appendix~\ref{app:base} describes how we adapt each method, when search stops, and which components can change.

We run three independent searches per optimizer. Each search selects a harness without access to the test questions. We evaluate the selected harness three times and report its mean accuracy.

\paragraph{Proposer inputs.}
We vary the proposer's input while holding screening, confirmation, acceptance, and edit limits fixed. We compare a diary, a ledger, and the evidence map. Here the ledger replaces the diary, whereas the Edit ledger baseline in Table~\ref{tab:main} uses both. All three prompts refer to \texttt{DIRECTIONS} for the third edit (Appendix~\ref{app:proposalprompt}). Only the map supplies these directions, identifying a failure mode and two components to try.

\subsection{Main Results}
\label{sec:main}

\evimapname leads both \textbf{question answering} benchmarks in mean accuracy (Table~\ref{tab:main}), ahead of Meta-Harness by 6.3 percentage points on OfficeQA and 8.6 on BrowseComp-Plus. GEPA has the highest single OfficeQA score (66.7\%), but its mean (62.9\%) trails all three \evimapname scores. On BrowseComp-Plus, Edit ledger ranks second (39.6\% versus 41.7\%), with overlapping ranges. As Appendix~\ref{app:judge} reports, an independent judge agrees with the benchmark on 96.3\% of the 2{,}719 answers recovered from BrowseComp-Plus transcripts.

On \textbf{AppWorld}, all six optimizers beat No Search on Challenge, the split used for selection, but trail it on Normal. \evimapname and Edit ledger score similarly on Challenge. Reflexion comes closest to No Search on Normal (96.1\% versus 96.2\%).

The gains provide a sense of how much room each benchmark leaves: largest where No Search is weak and smallest where it already scores highly, for every method we compare. When the baseline is strong, the optimizers differ the least.

\begin{figure}[!t]
\centering
\includegraphics[width=0.56\linewidth]{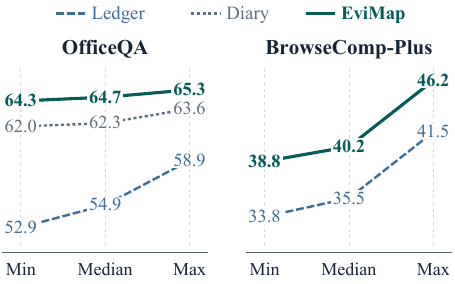}
\caption{\textbf{Test accuracy (\%) by proposer input.} Lines connect the minimum, median, and maximum across three searches. Scales differ by panel.}
\label{fig:abl}
\end{figure}

\subsection{Task Histories and Proposal Guidance}
\label{sec:isolation}

Figure~\ref{fig:abl} compares both controls with the map, which pairs successful and failed runs, marks the first divergent tool call, and guides the third edit.

On OfficeQA, mean accuracy rises from \textbf{62.6\%} with the diary to \textbf{64.8\%} with the map and its guidance. The lowest score with the map (64.3\%) exceeds the highest with the diary (63.6\%).

Relative to the ledger control, the map improves mean accuracy by 9.2 percentage points on OfficeQA and 4.8 on BrowseComp-Plus. On BrowseComp-Plus, however, the best ledger search outperforms two of the three searches with the map.

\section{Analysis}
\label{sec:analysis}

\subsection{Screening and Acceptance Rules}
\label{sec:abl}\label{sec:rules}

\begin{table}[!ht]
\centering
\caption{\textbf{OfficeQA test accuracy (\%).} $\Delta$ is the change in points from the corresponding mean in Table~\ref{tab:main}, calculated before rounding.}
\label{tab:variants}
\begin{tabularx}{0.62\linewidth}{lYYYYY}
\toprule
\rowcolor{ArxivTableHead}
& \multicolumn{3}{c}{\textbf{Search}} & & \\
\noalign{\vskip-\cmidrulewidth}\cmidrule(lr){2-4}
\rowcolor{ArxivTableHead}
\multirow{-2}{*}{\textbf{Change}} & 1 & 2 & 3 & \multirow{-2}{*}{\textbf{Mean}} & \multirow{-2}{*}{$\Delta$} \\
\midrule
\multicolumn{6}{l}{\textit{Starting from Meta-Harness}}\\
Add tolerance gate & 62.0 & 60.6 & 62.0 & 61.5 & $+3.0$\\
\midrule
\multicolumn{6}{l}{\textit{Starting from \evimapname}}\\
Restore baseline rules & 62.6 & 56.9 & 63.6 & 61.1 & $-3.7$\\
Remove growth cap & 59.6 & 60.6 & 65.3 & 61.8 & $-2.9$\\
\bottomrule
\end{tabularx}
\end{table}

Adding the gate alone raises mean OfficeQA accuracy from 58.5\% to 61.5\% (Table~\ref{tab:variants}). With the diary, \evimapname's full rules reach 62.6\%. Keeping the map but restoring Meta-Harness rules costs 3.7 points. Those rules prioritize recent failures and omit confirmation and the gate.

When every edit has valid outcomes on the same tasks, the baseline in~\eqref{eq:evimap-gain} affects whether the leader qualifies for a rerun but leaves the ranking unchanged. Averaging the two scores halves selection bias under Proposition~\ref{prop:gain}.

\begin{figure}[!b]
\centering
\includegraphics[width=0.46\linewidth]{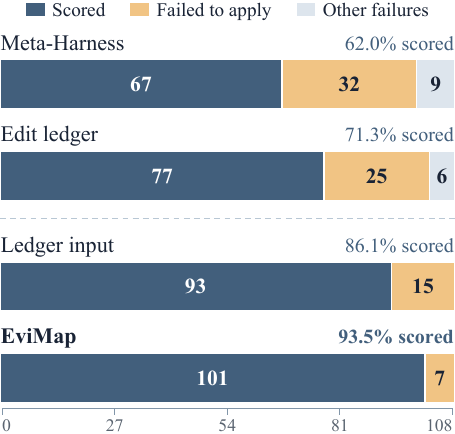}
\caption{\textbf{Proposal outcomes on BrowseComp-Plus.} Each bar covers 108 proposals. Below the dashed line, the evaluation rules are fixed as in Figure~\ref{fig:abl}.}
\label{fig:search}
\end{figure}

Removing the growth cap leaves the best score at 65.3\% but widens the range from 1.0 to 5.7 percentage points. The other two scores fall below 61\%. The file size limit still applies, so a large early edit can leave little room for later revisions.

\subsection{Search Efficiency}
\label{sec:cost}\label{sec:episodes}

Scored proposals pass execution checks and complete screening (Appendix~\ref{app:tally}). Of 108 proposals per method on BrowseComp-Plus, \evimapname scores 34 more than Meta-Harness (Figure~\ref{fig:search}), with 25 fewer failures applying edits, six fewer during generation, and three fewer during execution checks.

With evaluation rules fixed, the map yields eight more scored proposals than the ledger. All eight come from fewer failures to apply edits, down from 15 with the ledger to seven with the map.

\begin{table}[!ht]
\centering
\caption{\textbf{Search cost across three searches.} Panel (a) counts executor episodes. Panel (b) holds evaluation rules fixed and pools proposals and episodes before computing each rate.}
\label{tab:cost}
\begin{tabularx}{0.62\linewidth}{lYYY}
\toprule
\multicolumn{4}{c}{\textbf{(a) Executor episodes}}\\
\midrule
\rowcolor{ArxivTableHead}
Method & Mean & Range & Total\\
\midrule
\multicolumn{4}{l}{\textit{OfficeQA}}\\
Meta-Harness & 2,662 & 2,606\textendash 2,709 & 7,986\\
Edit ledger & 2,483 & 2,379\textendash 2,583 & 7,450\\
Ledger input & 3,224 & 3,152\textendash 3,349 & 9,673\\
\rowcolor{oursTint}\textbf{\evimapname} & 2,935 & 2,691\textendash 3,082 & 8,806\\
\addlinespace[3pt]
\multicolumn{4}{l}{\textit{BrowseComp-Plus}}\\
Meta-Harness & 3,497 & 2,913\textendash 3,857 & 10,492\\
Edit ledger & 3,532 & 3,357\textendash 3,727 & 10,595\\
Ledger input & 2,915 & 2,541\textendash 3,356 & 8,745\\
\rowcolor{oursTint}\textbf{\evimapname} & 3,123 & 2,780\textendash 3,409 & 9,369\\
\midrule
\multicolumn{4}{c}{\textbf{(b) Proposals scored per 1,000 episodes}}\\
\midrule
\end{tabularx}\par
\nointerlineskip
\begin{tabularx}{0.62\linewidth}{lYY}
\rowcolor{ArxivTableHead}
Input & OfficeQA & BrowseComp-Plus\\
\midrule
Ledger & 9.6 & 10.6\\
\rowcolor{oursTint}Evidence map & \textbf{10.9} & \textbf{10.8}\\
\bottomrule
\end{tabularx}
\end{table}

On BrowseComp-Plus, a failed confirmation on 24 tasks saves an evaluation on 150 selection tasks. Cost also depends on how many edits reach screening. \evimapname averages fewer executor episodes than Meta-Harness on BrowseComp-Plus and more on OfficeQA. The ranges overlap on both benchmarks (Table~\ref{tab:cost}a). Proposer calls and token counts differ by at most 6\% (Appendix~\ref{app:budget}).

\begin{figure}[t]
\centering
\includegraphics[width=0.85\linewidth]{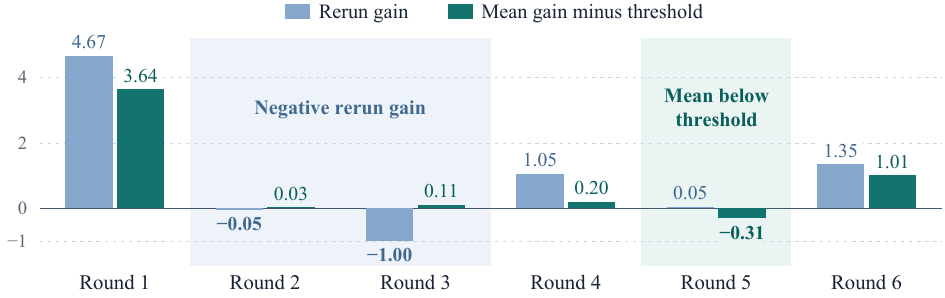}
\caption{\textbf{First six rounds of the second OfficeQA search.} Each pair of bars represents the leading edit in one round. Blue shows the gain on the rerun and green shows the mean gain minus the threshold in~\eqref{eq:evimap-confirm}. Shading marks the check that stopped the edit.}
\label{fig:confirmation}
\end{figure}

The map yields only three more scored proposals than the ledger on OfficeQA, yet its accuracy gain is nearly twice that on BrowseComp-Plus (Figure~\ref{fig:abl}). Proposals scored per 1{,}000 episodes rise from 9.6 to 10.9 on OfficeQA and from 10.6 to 10.8 on BrowseComp-Plus (Table~\ref{tab:cost}b). Among OfficeQA searches scoring 30 proposals each, the map outperforms both ledger runs (Table~\ref{tab:controlruns}).

\begin{table}[t]
\centering
\caption{\textbf{Independent retests on OfficeQA.} Each version runs six times per question. $\Delta$ is the mean gain in percentage points. A strict win requires more correct answers with the edit than with the parent.}
\label{tab:retests}
\begin{tabularx}{0.62\linewidth}{lYYYY}
\toprule
\rowcolor{ArxivTableHead}
& \multicolumn{2}{c}{\textbf{Pass rate (\%)}} & & \\
\noalign{\vskip-\cmidrulewidth}\cmidrule(lr){2-3}
\rowcolor{ArxivTableHead}
\multirow{-2}{*}{\textbf{History}} & Parent & Edited & \multirow{-2}{*}{$\Delta$} & \multirow{-2}{*}{\textbf{Strict wins}}\\
\midrule
All failed & 31.9 & 50.0 & $+18.1$ & 12/23 (52.2\%)\\
Mixed & 51.7 & 64.2 & $+12.5$ & 18/40 (45.0\%)\\
\bottomrule
\end{tabularx}
\end{table}

\subsection{Revisiting Apparent Fixes}
\label{sec:independent}

For each of 63 edit--question pairs on OfficeQA, we independently retest the parent and the edited harness six times each (Table~\ref{tab:retests}). The parent's mean pass rate is 51.7\% in the 40 cases with mixed histories. Even in the 23 cases where every prior attempt failed, it reaches 31.9\%.

The edited harnesses also perform better on questions with mixed histories (64.2\% versus 50.0\%). The gap between groups is wider for the parent, so the mean gain is larger on questions with only prior failures (18.1 versus 12.5 percentage points).

The edited harness wins 30 of the 63 comparisons (Appendix~\ref{app:falsecredit}). In 18 of those wins, the agent had already solved the question at least once. A mixed history rules out credit under~\eqref{eq:evimap-credit} even when an edit makes success more frequent.

\subsection{Case Study}
\label{sec:retest}

\paragraph{The checks reject different edits.}
Three of the six edits in Figure~\ref{fig:confirmation} pass both checks. In rounds~2 and~3, the mean clears the threshold despite a loss on the rerun. In round~5, the rerun gain is positive but the mean falls short. Thus each check in~\eqref{eq:evimap-confirm} rejects edits the other would advance.

\paragraph{An accepted edit can leave fixes unconfirmed.}
In round~6, the edit defines the Hill index and compound annual growth rates and discourages repeated tool calls. It passes both checks, yet only two of its five apparent fixes recur. Figure~\ref{fig:suppcase} in Appendix~\ref{app:worked} traces two questions from this round.

On question~0089, the parent had found the correct negative value in the 2016 Treasury Bulletin. The edited harness answers correctly once, then consults the 2021 edition and drops the minus sign. On question~0195, it succeeds twice. Five successes in nine earlier attempts yield a baseline of $0.55$, so each success adds $0.45$ to the gain in~\eqref{eq:evimap-gain}. Both successes help the edit pass confirmation. Under~\eqref{eq:evimap-credit}, however, \evimapname withholds credit because the agent had already solved this question.

\section{Conclusion}
\label{sec:conclusion}
On OfficeQA, edits raised the mean pass rate in both history groups despite winning only 30 of 63 retest comparisons. \evimapname uses task histories to separate the decision to retain an edit from the evidence for individual fixes. Under our assumptions, averaging two screening runs halves selection bias. Across tasks, a second success can favor questions the parent often solves, so reliable credit depends on how well past runs estimate the parent's success rate. \evimapname outperforms Meta-Harness on OfficeQA and BrowseComp-Plus and performs similarly on AppWorld. On OfficeQA, the map and its guidance help the proposer even when the evaluator already uses the same task histories. What an optimizer chooses to record is also a matter of design. Comparing a later success against earlier attempts on that task lets it decide whether to act on one run. This matters when runs are noisy.

\section{Limitations}
\label{sec:limitations}
Our analysis covers one screening round with complete outcomes and a fresh rerun. Corollary~\ref{cor:history} depends on how closely past runs track the current parent. Pooling versions can underestimate its success rate after a useful edit. Later evaluations can also change which fixes receive credit.

We fixed the search settings after the OfficeQA experiments and ran three searches per method with the same executor. The OfficeQA gain in Figure~\ref{fig:abl} reflects the combined effect of paired traces and guidance for the third proposal.

%% file: appendix.tex
\section{Theoretical Analysis}
\label{app:rerun-theory}

A rerun changes both the screening score and the set of fixes that enter memory. We first derive the bias of the score and the probability of credit on a single task. Sections~\ref{app:across} and~\ref{app:history-risk} show how variation in the parent's success rate across tasks affects the mean gain and the risk of false credit.

\subsection{Screening and reruns}
We condition on the histories, $S_t$, and the $K$ eligible edits before screening and assume complete outcomes. Let $\pi_i(e)$ and $\pi_i^0$ denote the probabilities of solving task $i$ on the first run with edit $e$ and parent $h_t$, respectively. Equation~\eqref{eq:evimap-gain} then gives
\begin{equation}
\mu(e)=\sum_{i\in S_t}\bigl(\pi_i(e)-p_{it}\bigr).
\label{eq:evimap-mu}
\end{equation}

The first screening results $\mathcal F_1$ determine the leader $e^*$ and the rerun event $R$. We analyze~\eqref{eq:evimap-credit} before the acceptance decision or the update in~\eqref{eq:evimap-update}.

\begin{assumption}[Fresh execution]
\label{ass:fresh}
On the rerun event $R$, every $i\in S_t$ satisfies
\begin{equation}
\Pr(s_{it}^{(2)}(e^*)=1\mid\mathcal F_1)=\pi_i(e^*).
\label{eq:evimap-fresh}
\end{equation}
\end{assumption}
We allow dependence across tasks and candidates in the first screening run.

\subsection{Proof of Proposition~\ref{prop:gain}}
Let $M=\max_e G_1(e)$. By Algorithm~\ref{alg:evimap}, $R=\{M>0\}$. Since $M\leq0$ outside $R$ and $M\geq G_1(e)$ for each $e$,
\begin{equation}
\begin{aligned}
\mathbb E[M\mid R]&\geq\mathbb E[M]\geq\max_e\mu(e)\\
&\geq\mathbb E[\mu(e^*)\mid R].
\end{aligned}
\end{equation}
Thus $B\geq0$. On $R$, equation~\eqref{eq:evimap-fresh} gives $\mathbb E[G_2\mid\mathcal F_1]=\mu(e^*)$. Taking expectations yields
\[
\begin{aligned}
\mathbb E[\bar G-\mu(e^*)\mid R]
&=\tfrac12\mathbb E[M-\mu(e^*)\mid R]\\
&=B/2.\quad\square
\end{aligned}
\]

The expected gain over the parent on $S_t$ is $\delta(e)=\sum_{i\in S_t}(\pi_i(e)-\pi_i^0)$. Thus
\[
\mu(e)-\delta(e)=\sum_{i\in S_t}(\pi_i^0-p_{it}).
\]
Both runs share this offset, so it persists in their average. We use $\sigma_t/2$ in~\eqref{eq:evimap-confirm} as a heuristic threshold.

\subsection{Proof of Proposition~\ref{prop:credit}}
Fix $i\in S_t$ with $k_{it}=b_{it}=0$ and $n_{it}\geq2$. The first screening results determine $A_i$. For arbitrary edits, equations~\eqref{eq:evimap-credit} and~\eqref{eq:evimap-fresh} imply
\begin{equation}
 \Pr(C_i\mid\mathcal F_1)=\mathbf 1_{A_i}\pi_i(e^*).
\label{eq:evimap-credit-factor}
\end{equation}
Write $\pi_i=\pi_i^0$ and suppose $\pi_i(e)=\pi_i$ for every edit. Since $A_i$ requires at least one edit to solve $i$, the union bound implies
\[
 \Pr(C_i)=\pi_i\Pr(A_i)\leq \pi_i\min\{1,K\pi_i\}.\quad\square
\]

\paragraph{Independent candidates.}
If the first outcomes on $i$ are independent across edits, then
\[
 \Pr(C_i)\leq\pi_i[1-(1-\pi_i)^K].
\]
Equality holds for $S_t=\{i\}$ since any success triggers a rerun of a successful edit. With $K=3$ and $\pi_i=0.1$, the probability is $2.71\%$, compared with $1\%$ for an edit fixed in advance.

\subsection{Proof of Corollary~\ref{cor:reliability}}
Since $C_i\subseteq A_i$ and $\Pr(C_i)>0$, a second success weights each possible leader by its success probability $P_i$. By~\eqref{eq:evimap-credit-factor},
\[
\mathbb E[P_i\mid C_i]=
\frac{\mathbb E[P_i^2\mid A_i]}{\mathbb E[P_i\mid A_i]}.
\]
Subtracting $\mathbb E[P_i\mid A_i]$ gives~\eqref{eq:evimap-variance} since the parent probability $\pi_i^0$ is fixed.

Let $q=\Pr(N_i\mid A_i)$. If $q=0$ or $1$, both sides of~\eqref{eq:evimap-reliability} equal $q$. Otherwise, the first results determine $N_i$, and~\eqref{eq:evimap-credit-factor} gives
\[
\begin{aligned}
a&=\Pr(C_i\mid A_i,N_i)=\mathbb E[P_i\mid A_i,N_i]\leq\pi_i^0,\\
b&=\Pr(C_i\mid A_i,N_i^c)=\mathbb E[P_i\mid A_i,N_i^c]>\pi_i^0.
\end{aligned}
\]
By Bayes' rule, the probability of crediting an edit that does not improve task $i$ decreases by
\[
q-\Pr(N_i\mid C_i)
=\frac{q(1-q)(b-a)}{qa+(1-q)b}>0.\quad\square
\]

\subsection{Confirmation across tasks}
\label{app:across}

\paragraph{Proof of Proposition~\ref{prop:across}.}
Draw $I$ from tasks in $S_t$ with $n_{it}\geq2$ and $k_{it}=b_{it}=0$. The task draw is independent of the screening runs. Conditional on $I$ and $\mathcal F_1$, equation~\eqref{eq:evimap-credit-factor} gives $\Pr(C\mid I,\mathcal F_1)=\mathbf 1_A P$. Thus $\rho=\mathbb E[P\mid A]$. For any bounded function $f$ of $P$ and $Q$,
\begin{equation}
\rho\,\mathbb E[f(P,Q)\mid C]
=\mathbb E[P f(P,Q)\mid A].
\label{eq:reweight}
\end{equation}
With $f(P,Q)=P-Q$, we subtract $\rho\,\mathbb E[D\mid A]$ from both sides to obtain
\[
\begin{aligned}
&\rho\bigl(\mathbb E[D\mid C]-\mathbb E[D\mid A]\bigr)\\
&\quad=\operatorname{Cov}(P,D\mid A)\\
&\quad=\operatorname{Var}(P\mid A)-\operatorname{Cov}(P,Q\mid A).\quad\square
\end{aligned}
\]
For a fixed task, $Q$ is constant and we recover~\eqref{eq:evimap-variance}.

\paragraph{Two tasks with identical histories.}
Let $S_t$ contain two equally weighted tasks and let $K=1$. Both histories contain exactly two failures and no successes, so $p_{1t}=p_{2t}=1/6$. A success on either task makes $G_1$ positive. Suppose the parent and the edit have success probabilities
\[
\begin{array}{c@{\qquad}ccc}
& \text{Parent } Q & \text{Edit } P & \text{Gain } D\\
\text{Task 1} & 0.8 & 0.8 & 0\\
\text{Task 2} & 0.1 & 0.4 & 0.3
\end{array}
\]
The edit solves the first task more often than the second, even though it improves only the second.

After one success, the task weights are proportional to $P$. After two successes, they are proportional to $P^2$. Only the first task can receive false credit, so the corresponding probabilities are
\[
\begin{aligned}
\Pr(N\mid A)&=\frac{0.8}{0.8+0.4}=\frac23,\\
\Pr(N\mid C)&=\frac{0.8^2}{0.8^2+0.4^2}=\frac45.
\end{aligned}
\]
The second task's share falls from $1/3$ to $1/5$, reducing the mean gain from $0.10$ to $0.06$.

\subsection{Historical evidence and false credit}
\label{app:history-risk}

\paragraph{Proof of Corollary~\ref{cor:history}.}
With at least $m$ observations and no successes, equation~\eqref{eq:evimap-rate} gives $p_{It}\leq 1/[2(m+1)]$. Let $u_m=1/[2(m+1)]+\epsilon$. The assumed bound on underestimation gives $Q\leq u_m$. On $N$, the edit succeeds at most as often as the parent, so $P\leq Q$. Substituting $f(P,Q)=\mathbf 1_N$ into~\eqref{eq:reweight} yields the bound
\[
\begin{aligned}
\rho\,\Pr(N\mid C)
&=\mathbb E[P\mathbf 1_N\mid A]\\
&\leq\mathbb E[Q\mathbf 1_N\mid A]\\
&\leq u_m\Pr(N\mid A).
\end{aligned}
\]
Setting $m=2$ as in~\eqref{eq:evimap-credit} gives~\eqref{eq:history-risk}.\quad$\square$

In the example in Section~\ref{app:across}, $\rho=(0.8^2+0.4^2)/(0.8+0.4)=2/3$. The first task requires $\epsilon\geq0.8-1/6$, so $1/6+\epsilon$ exceeds $\rho$. Both histories give the same estimate, but the parent is eight times as likely to solve the first task as the second.

\paragraph{When does the mean gain increase?}
The same bound on the parent gives a sufficient condition for the mean gain to rise across tasks. Let $\sigma_P$ and $\sigma_Q$ denote the standard deviations of $P$ and $Q$ conditional on $A$. Since $0\leq Q\leq u_m$, we have $(Q-u_m/2)^2\leq u_m^2/4$ and hence $\sigma_Q\leq u_m/2$. Applying the Cauchy--Schwarz inequality to~\eqref{eq:pooled-gain}, we obtain the lower bound
\[
\begin{aligned}
&\rho\bigl(\mathbb E[D\mid C]-\mathbb E[D\mid A]\bigr)\\
&\quad\geq \sigma_P(\sigma_P-\sigma_Q)\\
&\quad\geq \sigma_P(\sigma_P-u_m/2).
\end{aligned}
\]
Thus $\sigma_P>u_m/2$ suffices for a higher mean gain. This condition concerns the spread of the edited success rates. The bound on false credit in Corollary~\ref{cor:history} depends on their mean.

\subsection{Sensitivity to dependence across runs}
If the probability in~\eqref{eq:evimap-fresh} differs from $\pi_i(e^*)$ by at most $\eta_i$ on $R$, summing these deviations gives
\[
\left|\mathbb E[\bar G-\mu(e^*)\mid R]-B/2\right|
  \leq\tfrac12\sum_{i\in S_t}\eta_i.
\]
Under the equal probabilities of Proposition~\ref{prop:credit}, the same union bound gives
\[
\Pr(C_i)\leq
\min\{1,\pi_i+\eta_i\}\min\{1,K\pi_i\}.
\]
For $0<q<1$, dependence can shift each group's rerun success probability by at most $\eta_i$ from its value under Assumption~\ref{ass:fresh}. Thus $b-a>2\eta_i$ suffices for strict inequality in~\eqref{eq:evimap-reliability}. The exact expression for the change in mean gain in~\eqref{eq:evimap-variance} relies on a fresh rerun.

Under the historical bound $Q\leq u_m$ in Section~\ref{app:history-risk}, let $\eta=\max_i\eta_i$. On $A\cap N$, the chance of success on the rerun is at most $P+\eta\leq u_m+\eta$. Averaging over these cases gives
\[
\Pr(N\mid C)\leq
\frac{u_m+\eta}{\Pr(C\mid A)}\Pr(N\mid A).
\]
Here $\epsilon$ bounds how much the historical estimate understates the parent's success rate. The additional term $\eta$ accounts for dependence between the two runs of the edit.

\section{Experimental Setup}
\label{app:setup}

\paragraph{Benchmarks and data splits.}\label{app:tasks}
For \href{https://huggingface.co/datasets/databricks/officeqa}{OfficeQA Full} (246 questions), the evidence, selection, and test sets in Table~\ref{tab:splits} correspond to the HarnessOpt-Bench development, validation, and test sets. The agent searches 697 Treasury Bulletins and saves its answer to a file. BrowseComp-Plus uses a separate 400-question split and a local index. Neither benchmark allows web access.

On AppWorld, the agent calls APIs in Python. We split Challenge by scenario with a fixed seed.

\paragraph{Models and search budget.}\label{app:models}
Our reference setup runs both models locally (Table~\ref{tab:runtime}). We freeze the \href{https://huggingface.co/Qwen/Qwen3.8-27B}{Qwen3.8-27B} executor in thinking mode. The proposer, \href{https://huggingface.co/Qwen/Qwen3.8-Flash-Next-FP8}{Qwen3.8-Flash-Next (FP8)}, reads the harness and traces in a separate session.

Each search score averages three test runs. We compute the means, sample standard deviations, and gains in Table~\ref{tab:main} before rounding to one decimal place. No Search evaluates the initial harness directly. Its three OfficeQA scores (58.6\%, 48.5\%, and 57.6\%) yield a mean of 54.9\%.

\begin{table}[!b]
\centering
\caption{\textbf{Tasks by split.} Both AppWorld test sets use the harness selected on Challenge.}
\label{tab:splits}
\begin{tabularx}{0.62\linewidth}{lYYY}
\toprule
\rowcolor{ArxivTableHead}
Benchmark & Evidence & Selection & Test\\
\midrule
OfficeQA & 49 & 98 & 99\\
BrowseComp-Plus & 50 & 150 & 200\\
AppWorld Challenge & 48 & 99 & 270\\
AppWorld Normal & \textendash{} & \textendash{} & 168\\
\bottomrule
\end{tabularx}
\end{table}

\begin{table}[!t]
\centering
\caption{\textbf{Search rules for the diary, ledger and map configurations.} Rerun denotes a second screening run of the leader. Gate denotes the tolerance check on the selection set. All five configurations recheck changes on that set. Figure~\ref{fig:abl} compares the last three rows on OfficeQA and the ledger control with \evimapname on BrowseComp-Plus.}
\label{tab:policies}
\begin{tabularx}{\linewidth}{lLLYYL}
\toprule
\rowcolor{ArxivTableHead}
Configuration & History in prompt & Screening & Rerun & Gate & Growth limit\\
\midrule
Meta-Harness & Diary & Recent failures & No & No & File only\\
Edit ledger & Diary and ledger & Recent failures & No & Yes & File only\\
\midrule
Ledger control & Ledger & Stability groups & Yes & Yes & Per edit and file\\
Diary control & Diary & Stability groups & Yes & Yes & Per edit and file\\
\rowcolor{oursTint}\evimapname & Evidence map & Stability groups & Yes & Yes & Per edit and file\\
\bottomrule
\end{tabularx}
\end{table}

\paragraph{Baselines and controls.}\label{app:base}
Meta-Harness keeps a diary. Edit ledger adds a tolerance gate and appends a record of candidate edits to the diary. We adapt this record from RRSI~\citep{xia2026rrsiregularizedrecursiveselfimprovement} but omit its critic and budget schedule. Both controls use \evimapname's evaluation rules. The ledger control (Ledger input in Table~\ref{tab:cost}) replaces the diary with the record. We run the diary control only on OfficeQA, using the usual round summaries.

In all conditions in Figure~\ref{fig:abl}, the evaluator builds the map (Table~\ref{tab:policies}). The third proposal always receives the same instruction (Appendix~\ref{app:proposalprompt}). Only the map pairs successful and failed traces and supplies the \texttt{DIRECTIONS} summary referenced in that instruction. The controls also provide access to traces, but the proposer must identify useful comparisons unaided.

In Table~\ref{tab:variants}, we add only the gate to Meta-Harness. Both \evimapname variants keep the map. One restores the baseline screening and acceptance rules. The other removes the growth cap per edit but retains the file limit. We compute the differences in Table~\ref{tab:variants} from the pass counts over $99\times3$ trials per search.

\paragraph{Adaptations to VERSE.}
AFlow mixes uniform parent sampling with a preference for higher validation scores. It proposes one harness edit per round in place of a workflow assembled from its original operators. GEPA selects a parent from a Pareto frontier and mutates one component per round. A single counter cycles through the system prompt, workflow, memory and code hooks across all lineages. Only mutations that improve the minibatch score advance to validation. Reflexion edits only a shared memory file. It replaces earlier reflections with the same failure tag.

\paragraph{Stopping rules.}
Meta-Harness, Edit ledger, and \evimapname propose up to three edits per round for 12 rounds. For AFlow and GEPA, we check cumulative executor episodes before each round. We set the thresholds to \evimapname's mean episode counts of 2{,}935 on OfficeQA, 3{,}123 on BrowseComp-Plus, and 3{,}317 on AppWorld. The last round may exceed this budget. We cap the number of rounds at 60 on OfficeQA and 12 on the other benchmarks. Only the round limit applies to Reflexion.

Before each model call, the three adaptations check the length of the proposer's context. Earlier runs used the same 262{,}144-token limit without checking context length before each call.

\begin{table}[!b]
\centering
\caption{\textbf{Search budget and runtime limits.} The round and proposal limits in this table apply to Meta-Harness, Edit ledger and \evimapname.}
\label{tab:runtime}
\begin{tabularx}{0.62\linewidth}{lY}
\toprule
\rowcolor{ArxivTableHead}
Setting & Value\\
\midrule
Independent searches per optimizer & 3\\
Rounds per search & 12\\
Proposals per round & Up to 3\\
Test runs per selected harness & 3\\
\midrule
Executor turns per task & 100\\
Proposer turns per proposal & 60\\
Executor tokens per turn & 4,096\\
Proposer tokens per turn & 32,768\\
\bottomrule
\end{tabularx}
\end{table}

\section{Implementation Details of EviMap}
\label{app:impl}

\paragraph{Task histories and proposals.}
We treat the Markdown files as one component and group code edits by hook function. Changes outside the named hooks count as edits to helper code.

The history for question~0195 in round~6 of the second OfficeQA search spans nine observations from rounds~0, 1 and~4. For an edit retained unchanged, only the second screening outcome enters~\eqref{eq:evimap-rate} because the first helped select the winner.

We rerun up to 20 unstable tasks without a trace pair on the current harness, starting with estimates closest to $0.5$. We show at most three pairs, preferring current traces and giving lower priority to tasks shown in the previous round. We label any traces drawn from the parent harness.

In round~6, wrong answers account for the largest expected number of failures in~\eqref{eq:evimap-gap}. The map lists one prior attempt through the tool hook and two through the system prompt hook. The third proposal can use either (Appendix~\ref{app:proposalprompt}).

\begin{table}[!t]
\centering
\caption{\textbf{Search cost and test accuracy with the same evaluation rules.} Columns 1 to 3 follow search order. On OfficeQA the ledger scores 33, 30 and 30 proposals and the map scores 31, 30 and 35. The total counts scored proposals out of all recorded proposals. The map rows use the \evimapname searches in Table~\ref{tab:main}.}
\label{tab:controlruns}
\begin{tabularx}{\linewidth}{llYYYYYYY}
\toprule
\rowcolor{ArxivTableHead}
& & \multicolumn{3}{c}{Executor episodes} & \multicolumn{1}{c}{Scored} & \multicolumn{3}{c}{Test accuracy (\%)}\\
\noalign{\vskip-\cmidrulewidth}\cmidrule(lr){3-5}\cmidrule(lr){6-6}\cmidrule(l){7-9}
\rowcolor{ArxivTableHead}
Benchmark & Input & 1 & 2 & 3 & Total & 1 & 2 & 3\\
\midrule
OfficeQA & Ledger & 3,152 & 3,349 & 3,172 & 93/107 & 52.9 & 54.9 & 58.9\\
\rowcolor{oursTint}& Evidence map & 3,082 & 3,033 & 2,691 & 96/106 & 64.3 & 64.7 & 65.3\\
\addlinespace[2pt]
BrowseComp-Plus & Ledger & 2,541 & 2,848 & 3,356 & 93/108 & 33.8 & 35.5 & 41.5\\
\rowcolor{oursTint}& Evidence map & 3,409 & 3,180 & 2,780 & 101/108 & 46.2 & 38.8 & 40.2\\
\bottomrule
\end{tabularx}
\end{table}

\paragraph{Screening and confirmation.}
\evimapname reserves 10 of the 24 screening slots for unstable tasks, eight for stable passes and six for stable failures. We rank unstable tasks by proximity to $0.5$, rotate through stable passes in identifier order and take the longest failure streaks first. If a group runs out, we fill the remaining slots from the unused tasks in that same group order. The baseline gives priority to recent failures named in the proposals while reserving slots for passing tasks.

Missing outcomes after retries contribute nothing to~\eqref{eq:evimap-gain}. At test time, missing tasks remain in the denominator. We rerun only the leader, using the same tasks and estimates. The rerun gain must be strictly positive, but the mean gain may equal the threshold in~\eqref{eq:evimap-confirm}.

One observation suffices for screening. Credit in~\eqref{eq:evimap-credit} requires two or more consistent prior outcomes and two reversals. For a retained edit, the first full evidence evaluation replaces the screening counts in~\eqref{eq:evimap-update}. We compare it with the parent's latest evaluation. A change is confirmed only if the task is selected for a targeted rerun and the new outcome recurs.

\paragraph{Acceptance on the selection set.}
We keep the parent if fewer than 80\% of tasks in $\mathcal V$ have valid outcomes for both versions. Otherwise, we rerun each disagreement once under the edit. A missing or inconsistent rerun restores the parent's outcome. The first edit to reach the gate is accepted and sets $z^*$, the best pass rate and its pass count. A higher rate updates both. We reject an edit if its rate falls more than three percentage points below the best and the counts differ by at least three. With complete results this requires a loss of three tasks on OfficeQA, five on BrowseComp-Plus or three on AppWorld. Rejection restores the current parent.

\paragraph{Final selection.}
The initial harness is eligible but its score does not set the gate reference. We rank it and retained versions by recorded pass count, excluding versions with hook errors in over half the episodes. We retest the top two, scaling the fresh count to $|\mathcal V|$ if coverage is incomplete, and average the two counts per version. If the retest fails, we use the recorded count. Both rankings favor later versions on ties. A sole eligible version wins directly.

\paragraph{Edit size.}
The file size limit for \texttt{hooks.py} is 32,000 characters. If $R$ characters remain, the growth allowance per edit is
\[
g(R)=\begin{cases}
\lfloor R/2\rfloor & R\geq 4{,}000,\\
\min(R,2{,}000) & R<4{,}000.
\end{cases}
\]
We allow 10\% slack on $g(R)$. The ablation in Table~\ref{tab:variants} removes the per-edit growth cap but retains the overall file size limit.

\section{Additional Experimental Results}
\label{app:results}

\begin{figure}[!t]
\centering
\begingroup
\definecolor{evNote}{HTML}{455B72}
\definecolor{evPass}{HTML}{096C68}
\definecolor{evFail}{HTML}{A04721}
\definecolor{evRule}{HTML}{C5D1D8}
\definecolor{evPos}{HTML}{27897F}
\definecolor{evNeg}{HTML}{D37B4C}
\setlength{\unitlength}{1bp}
\newcommand{\evTxt}[4]{\put(#1,#2){\makebox(0,0)[#3]{#4}}}
\newcommand{\evRect}[5]{\put(#1,#2){\color{#5}\rule{#3bp}{#4bp}}}
\newcommand{\evFlow}[1]{\put(0,0){\ifdefined\pdfliteral\pdfliteral{q #1 Q}\else\ifdefined\pdfextension\pdfextension literal {q #1 Q}\else\fi\fi}}
\small
\resizebox{\linewidth}{!}{\begin{picture}(454,163)(0,18)
\color{black}
\evTxt{0}{174}{l}{\normalsize\bfseries (a)\enspace Outcomes of five apparent fixes}
\evTxt{218}{174}{l}{\normalsize\bfseries (b)\enspace Contributions to the screening gain}
\evTxt{0}{151}{l}{First run (all correct)}
\evTxt{139}{151}{l}{Rerun}
\newcommand{\evBand}[5]{\evFlow{#5 rg 34 #1 m 88 #1 74 #2 128 #2 c
  128 #3 l 74 #3 88 #4 34 #4 c h f}}
\evBand{118}{134}{123}{107}{.969 .843 .748}
\evBand{105}{121}{110}{94}{.889 .619 .437}
\evBand{92}{108}{97}{81}{.969 .843 .748}
\evBand{79}{63.5}{52.5}{68}{.341 .705 .660}
\evBand{66}{50.5}{39.5}{55}{.733 .880 .846}
\evRect{30}{55}{5}{63}{evNote}
\evRect{127}{97}{5}{37}{evFail}
\evRect{127}{39.5}{5}{24}{evPass}
\evTxt{24}{112.5}{r}{0060}
\evTxt{24}{99.5}{r}{\bfseries 0089}
\evTxt{24}{86.5}{r}{0121}
\evTxt{24}{73.5}{r}{\bfseries 0195}
\evTxt{24}{60.5}{r}{0066}
\evTxt{139}{115.5}{l}{\bfseries 3 incorrect}
\evTxt{139}{51.5}{l}{\bfseries 2 correct again}
\evRect{206}{27}{.45}{130}{evRule}
\evTxt{217}{151}{l}{Question}
\evTxt{217}{122}{l}{\bfseries 0089}
\evTxt{217}{106}{l}{$p_{it}=0.68$}
\evTxt{217}{59}{l}{\bfseries 0195}
\evTxt{217}{43}{l}{$p_{it}=0.55$}
\evTxt{267}{151}{l}{Run}
\evTxt{267}{125}{l}{First}
\evTxt{267}{104.5}{l}{Rerun}
\evTxt{267}{62.5}{l}{First}
\evTxt{267}{41.5}{l}{Rerun}
\evRect{382}{26}{.55}{114}{evNote}
\evRect{305}{140}{139.5}{.45}{evRule}
\evTxt{340.5}{151}{}{$-0.5$}
\evTxt{382}{151}{}{$0$}
\evTxt{423.5}{151}{}{$+0.5$}
\evFlow{0.79 0.83 0.86 RG 0.4 w [2 2] 0 d 
  340.5 140 m 340.5 26 l S 423.5 140 m 423.5 134 l S
  423.5 117 m 423.5 71 l S 423.5 33 m 423.5 26 l S}
\evRect{382}{119}{26.68}{12}{evPos}
\evRect{325.68}{98.5}{56.32}{12}{evNeg}
\evRect{382}{56.5}{37.35}{12}{evPos}
\evRect{382}{35.5}{37.35}{12}{evPos}
\evTxt{412.68}{125}{l}{$+0.32$}
\evTxt{321.68}{104.5}{r}{$-0.68$}
\evTxt{423.35}{62.5}{l}{$+0.45$}
\evTxt{423.35}{41.5}{l}{$+0.45$}
\end{picture}}
\endgroup
\caption{\textbf{Why accepting an edit does not confirm a fix.} (a) In round~6 of the second OfficeQA search, the edit appears to fix five errors. Only two answers remain correct on the rerun. (b) For each highlighted question, the bars show the observed outcome minus the estimated success probability $p_{it}$ before the edit.}
\label{fig:suppcase}
\end{figure}
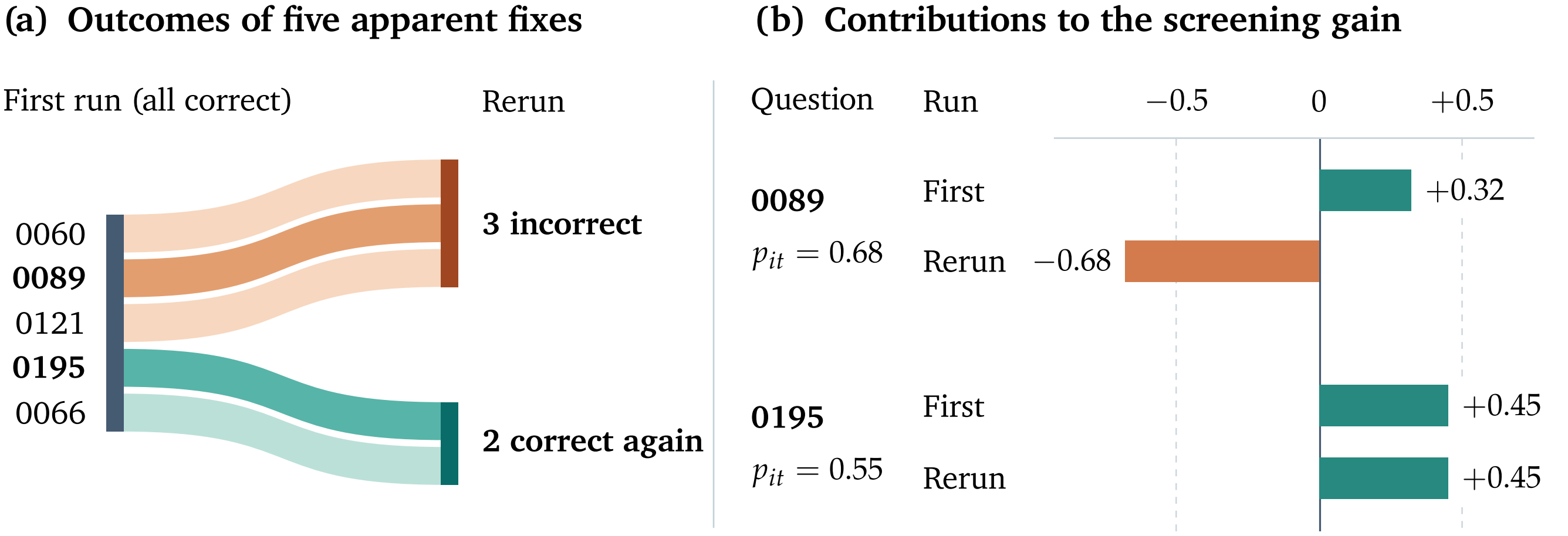

\subsection{Search cost and candidate outcomes}
\label{app:budget}\label{app:tally}

We pool executor episodes through final selection, excluding tests and independent retests (Table~\ref{tab:cost}b). For example, \evimapname scores 96 proposals in 8,806 OfficeQA episodes, or 10.9 per thousand. Proposer calls and token counts differ by at most 6\% between \evimapname and Meta-Harness on both benchmarks.

In Figure~\ref{fig:search}, \emph{Other failures} include six generation failures and three failed execution checks for Meta-Harness. Edit ledger has three of each, including two failed checks after preliminary scoring. Neither type occurs with the ledger control or \evimapname on BrowseComp-Plus.

\subsection{Variation across searches}
\label{app:perseed}

Three OfficeQA searches each score 30 proposals (Table~\ref{tab:controlruns}). Accuracy reaches 64.7\% with the map in search~2 and 54.9\% and 58.9\% with the ledger in searches~2 and~3, respectively. These independent searches evaluate the same number of proposals but different edits.

The diary control scores 62.0\%, 63.6\%, and 62.3\% on OfficeQA. Even its best score falls below the lowest score with the map. On BrowseComp-Plus, the best ledger score exceeds two of the three scores with the evidence map.

\subsection{Independent retests of apparent fixes}
\label{app:falsecredit}

Each pair in Table~\ref{tab:retests} links a retained edit to an OfficeQA question that the parent missed and the edited harness answered correctly. All prior attempts failed in 23 pairs, and outcomes were mixed in 40. We run each version six more times per pair and average pass rates within each group.

\begin{table}[!ht]
\centering
\caption{\textbf{Variation across retest pairs.} Standard deviations are in percentage points. The last column measures the spread of the paired differences in pass rate (edited minus parent).}
\label{tab:retestsd}
\begin{tabularx}{0.62\linewidth}{lYYYY}
\toprule
\rowcolor{ArxivTableHead}
Prior outcomes & Pairs & Parent & Edited & Difference\\
\midrule
All failed & 23 & 31.8 & 37.8 & 34.4\\
Mixed & 40 & 34.7 & 34.1 & 44.8\\
\bottomrule
\end{tabularx}
\end{table}

Several questions can share an edit. The mixed group has a smaller mean gain (Table~\ref{tab:retests}) but a wider spread in gains, even though pass rates with the edit vary less (Table~\ref{tab:retestsd}).

\subsection{Agreement with an independent judge}
\label{app:judge}

A separate 27B model~\citep{NEURIPS2023_91f18a12} independently rescores 2,719 BrowseComp-Plus answers recovered verbatim from transcripts. It agrees with the benchmark on 2,619 answers (96.3\%), accepts 99 answers the benchmark rejects, and rejects one the benchmark accepts. The 98 additional passes raise pooled accuracy on this subset by 3.6 percentage points. Disagreements involve missing middle names, units, and punctuation in dates.

\section{Case Studies}
\label{app:worked}

In round~6 of the second OfficeQA search, the leading edit adds statistical definitions and discourages repeated tool calls. Across 24 screening questions, the gain falls from $+2.35$ to $+1.35$ on the rerun. The edit passes both checks in~\eqref{eq:evimap-confirm}. Its rerun gain is positive, and its mean gain of $+1.85$ exceeds the threshold of $0.84$. Neither apparent fix in Figure~\ref{fig:suppcase}b receives credit.

\paragraph{Failure on the second attempt.}
The map flags question~0089 as unstable and shows the proposer where two parent runs diverge. At tool call~5, one query targets the Department of Energy. The other also names the Department of Agriculture.

The parent found $-118{,}255.50$ in the 2016 Treasury Bulletin. The edited harness answers correctly once, then consults the 2021 issue and returns $118{,}255.50$. Nine successes in 13 prior attempts give $p_{it}=(9+0.5)/(13+1)\approx 0.68$. The contribution falls from $+0.32$ to $-0.68$ (Figure~\ref{fig:suppcase}b).

\paragraph{Prior success on an unstable task.}
On question~0195, two parent runs diverge at the first tool call. The successful run reads the corpus index and the failed run lists files in the directory.

Five successes in nine prior attempts give $p_{it}=(5+0.5)/(9+1)=0.55$. Both runs with the edit succeed, each adding $1-0.55=0.45$ to the gain in~\eqref{eq:evimap-gain}. Under~\eqref{eq:evimap-credit}, \evimapname leaves this fix unconfirmed because the prior outcomes were mixed.

\paragraph{Retaining the parent harness.}
The edit passes selection and becomes the parent for round~7. Neither candidate reaches the expected number of successes. The best initial gain is $-0.70$, so the optimizer skips confirmation and keeps the parent.

In the third OfficeQA search, the optimizer keeps the version from round~5 through round~12 but selects the version from round~4 for testing.

\begingroup
\definecolor{evPromptBand}{HTML}{253F56}
\definecolor{evPromptLine}{HTML}{8299AA}
\newcommand{\evPromptFont}{\normalfont\small}
\newsavebox{\evPromptContent}
\makeatletter
\newenvironment{evPromptBlock}[1]{\par\addvspace{\medskipamount}\def\evPromptTitle{#1}\setlength{\fboxrule}{0.45pt}\setlength{\fboxsep}{4pt}\begin{lrbox}{\evPromptContent}\begin{minipage}{\dimexpr\linewidth-2\fboxrule-2\fboxsep\relax}\evPromptFont
    \setlength{\parskip}{0pt}\def\@xobeysp{\relax\leavevmode\space}\def\verbatim@font{\evPromptFont\rightskip=0pt plus 4em\relax\parfillskip=0pt plus .20\linewidth\relax}}{\end{minipage}\end{lrbox}\noindent\begin{minipage}{\linewidth}
    \setlength{\parskip}{0pt}\noindent\begingroup
    \setlength{\fboxsep}{0pt}\colorbox{evPromptBand}{\parbox{\linewidth}{\evPromptFont\bfseries\color{white}\raggedright
       \leftskip=5.45pt\rightskip=5.45pt plus 1fil
       \smallskip\evPromptTitle\par\smallskip}}\endgroup\par\nointerlineskip
    \noindent\fcolorbox{evPromptLine}{white}{\usebox{\evPromptContent}}\end{minipage}\par\addvspace{\medskipamount}}
\makeatother
\section{Prompts}
\label{app:prompts}

\subsection{Shared instructions}
For all three edits, the proposer uses the same interface to inspect the harness and traces. In Figure~\ref{fig:abl}, one of Prompts~1 to~3 fills the history slot in Prompt~0. Only the third proposal receives Prompt~4. Angle brackets mark placeholders and \texttt{[...]} marks omissions.

\begin{evPromptBlock}{Prompt 0. Shared proposer message}
\begin{verbatim}
You are the harness engineer for a frozen coding agent (the "executor"). The executor failed a number of software tasks under its current harness. Your job this round: diagnose WHY it fails and improve the harness so it succeeds more.
## The harness you may edit (submit via submit_proposal)
Its current files are under workspace/ in the run directory. Components:
  system_prompt.md | workflow.md | tool_notes/*.md | skills/*.md | middleware/*.md |
  subagents/*.md | memory.md | harness_code/hooks.py (EXECUTABLE)
Your edits must be GENERAL: task ids rotate; memorized answers will not transfer. Every round's edit is applied and measured on held-back validation tasks; the best round wins.
<branching instructions>
<hook interface and editing instructions>
## Your notes from previous rounds
<notes>
## Your previous proposals and outcomes
<history>
## Evidence
<run directory, failure index and execution summaries>
## Candidate generation
Propose the highest-impact harness change-set you can justify from the evidence this round.
\end{verbatim}
\end{evPromptBlock}

\subsection{Memory representations}
\textbf{Meta-Harness.} The diary contains notes and summaries of up to eight recent rounds. Each summary lists up to six predicted fixes and, when available, the observed outcomes.

\begin{evPromptBlock}{Prompt 1. Meta-Harness history template}
\begin{verbatim}
- round <round>: <description> [<files> files/<bytes>B] -> <verdict>
  kept=<kept> (<reason>); predicted <task IDs>
    prediction outcome: <counts>
Rounds are precious. Build on what worked (EFFECTIVE).
\end{verbatim}
\end{evPromptBlock}

\smallskip\noindent\textbf{Edit ledger.} The baseline appends this record to the diary. The ledger control replaces the round summaries with the record. Neither ledger identifies the questions behind each change in score.

\begin{evPromptBlock}{Prompt 2. Edit ledger template}
\begin{verbatim}
EDIT LEDGER (program-written, one line per evaluated candidate, oldest first, last 40). S* (best accepted val so far): <best> of <total>. Head's val: <current> of <total>.
A rejected mechanism is negative evidence; do not redraw it unchanged.
[...]
- r<round> <lens> | <components> | "<hypothesis>" | <screen result> | <validation result> |
  <change in tokens per episode> | <decision and reason>
\end{verbatim}
\end{evPromptBlock}

\noindent\textbf{\evimapname.} The evidence map replaces the round summaries. Prompt~3 shows excerpts from the second OfficeQA search just before round~6 (Appendix~\ref{app:worked}). The current harness comes from round~4. Its two ancestors are the initial harness and the version retained in round~1. The \texttt{STATUS} block pools their outcomes. Of the 49 questions, 16 have both successes and failures. The \texttt{CONTRAST} block pairs two runs on one such question, 0060. At the third tool call, the successful run searches for 1950 or 1951, while the failed run also includes 1952. Vertical bars separate fields.

\begin{evPromptBlock}{Prompt 3. EviMap on OfficeQA, round 6}
\begin{verbatim}
## Your notes from previous rounds
Your own notes from earlier rounds (written by you, not verified; outcome numbers are in MEASURED EFFECTS).
<proposer notes, if present>

## Your previous proposals and outcomes
## MEASURED EFFECTS [...]
### ANCHOR
lineage: r0 > r1 > r4 (head)
- head r4: evidence all 35/49; val 59/98 (journaled, 1 sweep + 17 flip reruns)
Every candidate is applied to the current head (r4) [...]

### STATUS of the current harness on the evidence set [...]
- per-task results over the head and its last two ancestors: unstable (passed and failed) 16 |
  always passed 26 | always failed 7; pass rate p = (passes + 0.5) / (runs + 1) [...]
\end{verbatim}
\end{evPromptBlock}

\begin{evPromptBlock}{Prompt 3. EviMap on OfficeQA (continued)}
\begin{verbatim}
### CONTRAST [...]
- officeqa-uid0060: p 0.62 over 11 runs; failing run WRONG;
  tool calls: passing run 17, failing run 12 [...]
  step 3, first difference:
    passing: bash: [...]
      grep -i "1950\|1951" | head -20 [...]
  | failing: bash: [...]
      grep -i "195[0-2]" | head -20 [...]

### DIRECTIONS [...]
LARGEST GAP: WRONG - about 10.3 of 49 dev tasks fail this way on an average run [...]
Least tried: hooks:tools, hooks:system_prompt.

### EFFECTS [...]
- r5/a not_committed workflow | fixed STOPPED +0 | WALL +0 | WRONG +0
    | broke -> WRONG 0 | STOPPED 0 | WALL 0 | moved 0 (unconf +4/-3)
    | screen 15 vs 14 | score +1.05, 2nd pass +0.05, mean +0.55 (bar 0.86) [...]
\end{verbatim}
\end{evPromptBlock}

The last entry in \texttt{EFFECTS} refers to the edit in round~5 of Figure~\ref{fig:confirmation}. Its gain remains positive on the rerun, but the mean of $0.55$ falls short of the threshold of $0.86$. Four apparent fixes and three regressions remain unconfirmed. The next proposer sees the scores alongside these counts.
\subsection{Proposal generation}
\label{app:proposalprompt}
The third proposal in each condition of Figure~\ref{fig:abl} receives Prompt~4. Here \emph{dataset} denotes the failure mode with the largest expected count. In Prompt~3, \texttt{DIRECTIONS} identifies this mode as \texttt{WRONG} and suggests the tool and system prompt hooks. With either control, the proposer must infer the failure mode and the least frequently tried components from the diary or ledger.

\begin{evPromptBlock}{Prompt 4. Third proposal}
\begin{verbatim}
This round your proposal must work on the LARGEST GAP dataset through one of its least-tried parts as listed in DIRECTIONS.
\end{verbatim}
\end{evPromptBlock}

\smallskip\noindent The proposer calls \texttt{submit\_proposal} with the fields below. It specifies the replacement text for each edited file and lists the tasks it expects to fix. These predictions appear in the diary. Listing a task does not earn credit under~\eqref{eq:evimap-credit}. The optional fields are \texttt{rationale}, \texttt{at\_risk} and \texttt{base\_round}. \evimapname edits the current harness.

\begin{evPromptBlock}{Tool call. Arguments to submit\_proposal}
  \renewcommand{\evPromptFont}{\normalfont\ttfamily\small}
\begin{verbatim}
{
  "description": "<proposed change>",
  "edits": [
    {
      "path": "<file path>",
      "content": "<replacement text>"
    }
  ],
  "predicted_fixes": ["<task ID>"]
}
\end{verbatim}
\end{evPromptBlock}

\subsection{Initial executor prompts}
On each benchmark, all methods use the same initial prompt in \texttt{system\_prompt.md}. Task instructions arrive separately. On OfficeQA and BrowseComp-Plus, the agent writes its answer to a file. On AppWorld, it calls an API to complete the task. Reflexion can update memory but cannot edit these initial instructions (Appendix~\ref{app:base}).

\begin{evPromptBlock}{Prompt 5. OfficeQA executor}
\begin{verbatim}
You are a careful grounded-reasoning agent answering questions from a document corpus (OfficeQA). Your working directory is /app. You have a `bash` tool (runs shell commands; state persists across calls) and a `submit` tool (takes no arguments).

Work until you have a well-supported exact answer grounded in the corpus. Run shell commands to search and read the documents. The corpus location is given in the task instructions (typically /app/corpus/ with an index file /app/corpus/index.txt); grep/search it to find the relevant documents, then read them. Use Python (python3) for calculations when it makes an analysis more reliable; the environment has no network access, so do not try to install packages.

Cross-check facts and calculations; scoring uses a numeric tolerance, so report precise numbers in the requested units.

The grader reads /app/answer.txt. When ready, write only the exact answer requested by the task to that file, e.g. `printf '%s\n' '2,602' > /app/answer.txt` (no explanation, label, markdown or surrounding prose), check it with `cat /app/answer.txt`, then call `submit`. Never modify benchmark tests, verifier files, or expected answers.
\end{verbatim}
\end{evPromptBlock}

\begin{evPromptBlock}{Prompt 6. BrowseComp-Plus executor}
\begin{verbatim}
You are a careful deep-research agent answering questions from a fixed document corpus (BrowseComp-Plus).
Your working directory is /app. You have a `bash` tool (runs shell commands; state persists across calls) and a `submit` tool (takes no arguments).
Work until you have a well-supported answer grounded in the corpus. Use the `search` command (`search "<query>"`, BM25 over the corpus, top 5 documents with snippets) to find relevant documents, then read them in full at /app/corpus/<docid>.txt. The environment has no network access, so do not try to install packages or browse the web. Cross-check the facts you rely on.
The grader reads /app/answer.txt. When ready, write your response to that file in the shape the task asks for, check it with `cat /app/answer.txt`, then call `submit`. Never modify benchmark tests, verifier files, or expected answers.
\end{verbatim}
\end{evPromptBlock}

\begin{evPromptBlock}{Prompt 7. AppWorld executor}
\begin{verbatim}
You are a careful agent that completes tasks for a user by operating a set of apps (AppWorld: e.g. email, phone, calendar-like apps, music, payments, notes, file system, shopping). Your working directory is /app. You have a `bash` tool (runs shell commands; state persists across calls) and a `submit` tool (takes no arguments).
The apps are reached only through Python code run by the `aw` command (see the task instructions):
`aw <<'PY' ... PY` runs the code in a persistent Python session where `apis` is predefined, and prints the output. Discover what you need step by step: list the apps and their APIs with apis.api_docs, read an API's documentation before calling it, log in to an app with the supervisor's credentials (apis.supervisor.show_account_passwords()), and handle paginated results (page_index) so that nothing is missed. Check each result before relying on it. The environment has no network access beyond these apps.

When the task is done, call apis.supervisor.complete_task() through `aw` (with answer=... if the task asks a question: give only the exact answer value, e.g. a name or a number), then call `submit`.
Never modify benchmark tests, verifier files, or expected answers.
\end{verbatim}
\end{evPromptBlock}

\endgroup

%% file: main.bbl
\begin{thebibliography}{31}
\providecommand{\natexlab}[1]{#1}

\bibitem[{Agrawal et~al.(2026)Agrawal, Tan, Soylu, Ziems, Khare, Opsahl-Ong,
  Singhvi, Shandilya, Ryan, Jiang, Potts, Sen, Dimakis, Stoica, Klein, Zaharia,
  and Khattab}]{ICLR2026_0e9e708b}
Lakshya~A Agrawal, Shangyin Tan, Dilara Soylu, Noah Ziems, Rishi Khare, Krista
  Opsahl-Ong, Arnav Singhvi, Herumb Shandilya, Michael~J Ryan, Meng Jiang,
  Christopher Potts, Koushik Sen, Alex Dimakis, Ion Stoica, Dan Klein, Matei
  Zaharia, and Omar Khattab. 2026.
\newblock \href
  {https://proceedings.iclr.cc/paper_files/paper/2026/file/0e9e708b6f48e14fd0ac29e167413f76-Paper-Conference.pdf}
  {{GEPA}: Reflective prompt evolution can outperform reinforcement learning}.
\newblock In \emph{International Conference on Learning Representations},
  volume 2026, pages 8479--8565.

\bibitem[{Chen et~al.(2026{\natexlab{a}})Chen, Chen, and
  Vong}]{chen2026visible}
Jianlin Chen, Wenhui Chen, and Chi~Man Vong. 2026{\natexlab{a}}.
\newblock Visible but not avoided: State-dependent re-proposal of rejected
  candidates in catalog-based {LLM} optimization loops.
\newblock \emph{arXiv preprint~arXiv:2610.15738}.

\bibitem[{Chen et~al.(2026{\natexlab{b}})Chen, Ma, Zhuang, Nie, Zou,
  Sharifymoghaddam, Liu, Green, Patel, Meng, Su, Li, Hong, Shi, Liu,
  Oyarhoseini, Thakur, Zhang, Gao, Chen, and Lin}]{chen-etal-2026-browsecomp}
Zijian Chen, Xueguang Ma, Shengyao Zhuang, Ping Nie, Kai Zou, Sahel
  Sharifymoghaddam, Andrew Liu, Joshua Green, Kshama Patel, Ruoxi Meng, Mingyi
  Su, Yanxi Li, Haoran Hong, Xinyu Shi, Xuye Liu, Hosna Oyarhoseini, Nandan
  Thakur, Crystina Zhang, Luyu Gao, and 2 others. 2026{\natexlab{b}}.
\newblock \href {https://doi.org/10.18653/v1/2026.acl-long.1023}
  {{BrowseComp-Plus}: A fair and disentangled evaluation benchmark for deep
  search agents}.
\newblock In \emph{Proceedings of the 64th Annual Meeting of the {A}ssociation
  for {C}omputational {L}inguistics (Volume 1: Long Papers)}, pages
  22349--22370, San Diego, California, United States. Association for
  Computational Linguistics.

\bibitem[{Cheng et~al.(2024)Cheng, Nie, and Swaminathan}]{cheng2024trace}
Ching-An Cheng, Allen Nie, and Adith Swaminathan. 2024.
\newblock Trace is the next autodiff: Generative optimization with rich
  feedback, execution traces, and {LLMs}.
\newblock \emph{Advances in Neural Information Processing Systems},
  37:71596--71642.

\bibitem[{Cheng et~al.(2026)Cheng, Liu, Shan, Wang, Zhu, Ma, Wang, Guo, Lin,
  and Wang}]{cheng2026mem2evolve}
Zihao Cheng, Zeming Liu, Yingyu Shan, Xinyi Wang, Xiangrong Zhu, Yunpu Ma,
  Hongru Wang, Yuhang Guo, Wei Lin, and Yunhong Wang. 2026.
\newblock {Mem2Evolve}: Towards self-evolving agents via co-evolutionary
  capability expansion and experience distillation.
\newblock In \emph{Proceedings of the 64th Annual Meeting of the Association
  for Computational Linguistics (Volume 1: Long Papers)}, pages 20784--20831.

\bibitem[{Fernando et~al.(2024)Fernando, Banarse, Michalewski, Osindero, and
  Rockt\"{a}schel}]{pmlr-v235-fernando24a}
Chrisantha Fernando, Dylan~Sunil Banarse, Henryk Michalewski, Simon Osindero,
  and Tim Rockt\"{a}schel. 2024.
\newblock \href {https://proceedings.mlr.press/v235/fernando24a.html}
  {Promptbreeder: Self-referential self-improvement via prompt evolution}.
\newblock In \emph{Proceedings of the 41st International Conference on Machine
  Learning}, volume 235 of \emph{Proceedings of Machine Learning Research},
  pages 13481--13544. PMLR.

\bibitem[{Hu et~al.(2025)Hu, Lu, and Clune}]{hu2025automated}
Shengran Hu, Cong Lu, and Jeff Clune. 2025.
\newblock Automated design of agentic systems.
\newblock In \emph{International Conference on Learning Representations},
  volume 2025, pages 21344--21377.

\bibitem[{Jeffreys(1946)}]{jeffreys1946invariant}
Harold Jeffreys. 1946.
\newblock An invariant form for the prior probability in estimation problems.
\newblock \emph{Proceedings of the Royal Society of London. Series A,
  Mathematical and physical sciences}, pages 453--461.

\bibitem[{Lee et~al.(2026)Lee, Nair, Zhang, Lee, Khattab, and
  Finn}]{lee2026meta}
Yoonho Lee, Roshen Nair, Qizheng Zhang, Kangwook Lee, Omar Khattab, and Chelsea
  Finn. 2026.
\newblock {Meta-Harness}: End-to-end optimization of model harnesses.
\newblock \emph{arXiv preprint~arXiv:2603.28052}.

\bibitem[{Lin et~al.(2026)Lin, Liu, Pan, Lin, Dou, Xi, Huang, Yan, Han, Gui,
  and Jiang}]{lin2026agenticharnessengineeringobservabilitydriven}
Jiahang Lin, Shichun Liu, Chengjun Pan, Lizhi Lin, Shihan Dou, Zhiheng Xi,
  Xuanjing Huang, Hang Yan, Zhenhua Han, Tao Gui, and Yu-Gang Jiang. 2026.
\newblock \href {https://arxiv.org/abs/2604.25850} {Agentic harness
  engineering: Observability-driven automatic evolution of coding-agent
  harnesses}.
\newblock \emph{arXiv preprint~arXiv:2604.25850}.

\bibitem[{Luo et~al.(2026)Luo, Xue, Wang, Hu, and Deng}]{luo2026harnessbank}
Xiaotian Luo, Dizhan Xue, Fengxingyu Wang, Chuanrui Hu, and Yafeng Deng. 2026.
\newblock {HarnessBank}: Semantic gene-bank search with gated verification for
  agent-harness self-evolution.
\newblock \emph{arXiv preprint~arXiv:2607.13683}.

\bibitem[{Madaan et~al.(2023)Madaan, Tandon, Gupta, Hallinan, Gao, Wiegreffe,
  Alon, Dziri, Prabhumoye, Yang, Gupta, Majumder, Hermann, Welleck,
  Yazdanbakhsh, and Clark}]{selfrefine2023}
Aman Madaan, Niket Tandon, Prakhar Gupta, Skyler Hallinan, Luyu Gao, Sarah
  Wiegreffe, Uri Alon, Nouha Dziri, Shrimai Prabhumoye, Yiming Yang, Shashank
  Gupta, Bodhisattwa~Prasad Majumder, Katherine Hermann, Sean Welleck, Amir
  Yazdanbakhsh, and Peter Clark. 2023.
\newblock \href {https://doi.org/10.52202/075280-2019} {{Self-Refine}:
  Iterative refinement with self-feedback}.
\newblock In \emph{Advances in Neural Information Processing Systems
  (NeurIPS)}, volume~36, pages 46534--46594.

\bibitem[{Opsahl-Ong et~al.(2026)Opsahl-Ong, Singhvi, Collins, Zhou, Wang,
  Baheti, Oertell, Portes, Havens, Elsen, Bendersky, Zaharia, and
  Chen}]{opsahlong2026officeqaproenterprisebenchmark}
Krista Opsahl-Ong, Arnav Singhvi, Jasmine Collins, Ivan Zhou, Cindy Wang,
  Ashutosh Baheti, Owen Oertell, Jacob Portes, Sam Havens, Erich Elsen, Michael
  Bendersky, Matei Zaharia, and Xing Chen. 2026.
\newblock \href {https://arxiv.org/abs/2603.08655} {{OfficeQA Pro}: An
  enterprise benchmark for end-to-end grounded reasoning}.
\newblock \emph{arXiv preprint~arXiv:2603.08655}.

\bibitem[{Rabanser et~al.(2026)Rabanser, Kapoor, Kirgis, Liu, Utpala, and
  Narayanan}]{pmlr-v306-rabanser26a}
Stephan Rabanser, Sayash Kapoor, Peter Kirgis, Kangheng Liu, Saiteja Utpala,
  and Arvind Narayanan. 2026.
\newblock \href {https://proceedings.mlr.press/v306/rabanser26a.html} {Towards
  a science of {AI} agent reliability}.
\newblock In \emph{Proceedings of the 43rd International Conference on Machine
  Learning}, volume 306 of \emph{Proceedings of Machine Learning Research},
  pages 102769--102820. PMLR.

\bibitem[{Shinn et~al.(2023)Shinn, Cassano, Gopinath, Narasimhan, and
  Yao}]{shinn2023reflexion}
Noah Shinn, Federico Cassano, Ashwin Gopinath, Karthik Narasimhan, and Shunyu
  Yao. 2023.
\newblock Reflexion: Language agents with verbal reinforcement learning.
\newblock \emph{Advances in Neural Information Processing Systems},
  36:8634--8652.

\bibitem[{Trivedi et~al.(2024)Trivedi, Khot, Hartmann, Manku, Dong, Li, Gupta,
  Sabharwal, and Balasubramanian}]{trivedi2024appworld}
Harsh Trivedi, Tushar Khot, Mareike Hartmann, Ruskin Manku, Vinty Dong, Edward
  Li, Shashank Gupta, Ashish Sabharwal, and Niranjan Balasubramanian. 2024.
\newblock {AppWorld}: A controllable world of apps and people for benchmarking
  interactive coding agents.
\newblock In \emph{Proceedings of the 62nd Annual Meeting of the Association
  for Computational Linguistics (Volume 1: Long Papers)}, pages 16022--16076.

\bibitem[{Ursekar et~al.(2026)Ursekar, Shanker, Maurya, Yasser, Kalmath,
  Chatrath, and Xue}]{ursekar2026harnessopt}
Varun Ursekar, Apaar Shanker, Yash Maurya, Shehab Yasser, Vijay~S Kalmath,
  Veronica Chatrath, and Yuan Xue. 2026.
\newblock {HarnessOpt-Bench}: Evaluating {LLMs} at harness optimization.
\newblock \emph{arXiv preprint~arXiv:2608.06301}.

\bibitem[{Wang et~al.(2023)Wang, Xie, Jiang, Mandlekar, Xiao, Zhu, Fan, and
  Anandkumar}]{wang2023voyager}
Guanzhi Wang, Yuqi Xie, Yunfan Jiang, Ajay Mandlekar, Chaowei Xiao, Yuke Zhu,
  Linxi Fan, and Anima Anandkumar. 2023.
\newblock Voyager: An open-ended embodied agent with large language models.
\newblock \emph{arXiv preprint~arXiv:2305.16291}.

\bibitem[{Wang et~al.(2026{\natexlab{a}})Wang, Feng, Wu, Li, Xie, Ren, Zhu,
  Han, Meng, Feng, and Liu}]{wang2026deepresearchagentswrongspanlevel}
Jiaming Wang, Ziteng Feng, Jiangtao Wu, Ruihao Li, Qianqian Xie, Yuxiang Ren,
  He~Zhu, Xueming Han, Fanyu Meng, Junlan Feng, and Jiaheng Liu.
  2026{\natexlab{a}}.
\newblock \href {https://arxiv.org/abs/2606.02060} {Where do deep-research
  agents go wrong? {S}pan-level error localization in agent trajectories}.
\newblock \emph{arXiv preprint~arXiv:2606.02060}.

\bibitem[{Wang et~al.(2026{\natexlab{b}})Wang, Panaganti, and
  Zhou}]{wang2026more}
Ruhan Wang, Kishan Panaganti, and Dongruo Zhou. 2026{\natexlab{b}}.
\newblock More memory, worse agents: Error reproduction and anti-persistence in
  {LLM} agents.
\newblock \emph{arXiv preprint~arXiv:2610.27406}.

\bibitem[{Wang et~al.(2026{\natexlab{c}})Wang, Ge, Wang, Wang, Xu, Frandsen,
  Fu, Wilson, and Reddy}]{wang2026verse}
Zekai Wang, Yingqiang Ge, Zekun Wang, Hai Wang, Yuhui Xu, Joshua Frandsen,
  Shancong Fu, Ashia~C Wilson, and Chandan~K Reddy. 2026{\natexlab{c}}.
\newblock {VERSE}: Verified self-evolving optimizer for agent harnesses.
\newblock \emph{arXiv preprint~arXiv:2610.02616}.

\bibitem[{Xia et~al.(2026)Xia, Han, Wang, Chen, Zhuang, Lee, Huang, Yu, CuiZhu,
  Ming, Yao, Gokturk, Pfister, and
  Lee}]{xia2026rrsiregularizedrecursiveselfimprovement}
Peng Xia, Rujun Han, Zifeng Wang, Yanfei Chen, Yufan Zhuang, Yoonho Lee,
  Chengsong Huang, Han Yu, Zhongying CuiZhu, Yifei Ming, Huaxiu Yao, Burak
  Gokturk, Tomas Pfister, and Chen-Yu Lee. 2026.
\newblock \href {https://arxiv.org/abs/2609.24972} {{RRSI}: Regularized
  recursive self-improvement of agent harnesses}.
\newblock \emph{arXiv preprint~arXiv:2609.24972}.

\bibitem[{Yang et~al.(2024)Yang, Wang, Lu, Liu, Le, Zhou, and
  Chen}]{yang2024large}
Chengrun Yang, Xuezhi Wang, Yifeng Lu, Hanxiao Liu, Quoc~V Le, Denny Zhou, and
  Xinyun Chen. 2024.
\newblock Large language models as optimizers.
\newblock In \emph{International Conference on Learning Representations},
  volume 2024, pages 12028--12068.

\bibitem[{Yao et~al.(2024)Yao, Shinn, Razavi, and Narasimhan}]{yao2024tau}
Shunyu Yao, Noah Shinn, Pedram Razavi, and Karthik Narasimhan. 2024.
\newblock $\tau$-bench: A benchmark for tool-agent-user interaction in
  real-world domains.
\newblock \emph{arXiv preprint~arXiv:2406.12045}.

\bibitem[{Zhang et~al.(2025)Zhang, Xiang, Yu, Teng, Chen, Chen, Zhuge, Cheng,
  Hong, Wang, Zheng, Liu, Luo, and Wu}]{ICLR2025_5492ecbc}
Jiayi Zhang, Jinyu Xiang, Zhaoyang Yu, Fengwei Teng, XiongHui Chen, Jiaqi Chen,
  Mingchen Zhuge, Xin Cheng, Sirui Hong, Jinlin Wang, Bingnan Zheng, Bang Liu,
  Yuyu Luo, and Chenglin Wu. 2025.
\newblock \href
  {https://proceedings.iclr.cc/paper_files/paper/2025/file/5492ecbce4439401798dcd2c90be94cd-Paper-Conference.pdf}
  {{AFlow}: Automating agentic workflow generation}.
\newblock In \emph{International Conference on Learning Representations},
  volume 2025, pages 34040--34077.

\bibitem[{Zhang et~al.(2026{\natexlab{a}})Zhang, Liu, Wang, Lin, Li, and
  Tao}]{zhang2026causal}
Junjie Zhang, Shunyu Liu, Haoyu Wang, Ting-En Lin, Yongbin Li, and Dacheng Tao.
  2026{\natexlab{a}}.
\newblock Causal improvement graph for agentic harness optimization.
\newblock \emph{arXiv preprint~arXiv:2610.05039}.

\bibitem[{Zhang et~al.(2026{\natexlab{b}})Zhang, Zhou, Song, Chen, Tian, Yang,
  Ma, Li, Feng, Li, Jin, and
  Xu}]{zhang2026harnesscompassguidingautomaticharness}
Luan Zhang, Ruochen Zhou, Dandan Song, Zhengyu Chen, Yuhang Tian, Jun Yang,
  Huipeng Ma, Chenhao Li, Guangyuan Feng, Xudong Li, Yizhou Jin, and Yan Xu.
  2026{\natexlab{b}}.
\newblock \href {https://arxiv.org/abs/2608.01918} {{HarnessCompass}: Guiding
  automatic harness evolution toward generalizable and effective agent
  harnesses}.
\newblock \emph{arXiv preprint~arXiv:2608.01918}.

\bibitem[{Zhao et~al.(2024)Zhao, Huang, Xu, Lin, Liu, and
  Huang}]{zhao2024expel}
Andrew Zhao, Daniel Huang, Quentin Xu, Matthieu Lin, Yong-Jin Liu, and Gao
  Huang. 2024.
\newblock {ExpeL}: {LLM} agents are experiential learners.
\newblock In \emph{Proceedings of the AAAI Conference on Artificial
  Intelligence}, volume~38, pages 19632--19642.

\bibitem[{Zheng et~al.(2025)Zheng, Fatemi, Jin, Wang, Gandhi, Song, Gu,
  Srinivasa, Liu, Neubig, and Su}]{zheng2025skillweaverwebagentsselfimprove}
Boyuan Zheng, Michael~Y. Fatemi, Xiaolong Jin, Zora~Zhiruo Wang, Apurva Gandhi,
  Yueqi Song, Yu~Gu, Jayanth Srinivasa, Gaowen Liu, Graham Neubig, and Yu~Su.
  2025.
\newblock \href {https://arxiv.org/abs/2504.07079} {{SkillWeaver}: Web agents
  can self-improve by discovering and honing skills}.
\newblock \emph{arXiv preprint~arXiv:2504.07079}.

\bibitem[{Zheng et~al.(2023)Zheng, Chiang, Sheng, Zhuang, Wu, Zhuang, Lin, Li,
  Li, Xing, Zhang, Gonzalez, and Stoica}]{NEURIPS2023_91f18a12}
Lianmin Zheng, Wei-Lin Chiang, Ying Sheng, Siyuan Zhuang, Zhanghao Wu, Yonghao
  Zhuang, Zi~Lin, Zhuohan Li, Dacheng Li, Eric Xing, Hao Zhang, Joseph
  Gonzalez, and Ion Stoica. 2023.
\newblock \href {https://doi.org/10.52202/075280-2020} {Judging
  {LLM-as-a-Judge} with {MT-Bench} and {Chatbot Arena}}.
\newblock In \emph{Advances in Neural Information Processing Systems},
  volume~36, pages 46595--46623. \mbox{Curran Associates, Inc.}

\bibitem[{Zhou et~al.(2022)Zhou, Muresanu, Han, Paster, Pitis, Chan, and
  Ba}]{zhou2022large}
Yongchao Zhou, Andrei~Ioan Muresanu, Ziwen Han, Keiran Paster, Silviu Pitis,
  Harris Chan, and Jimmy Ba. 2022.
\newblock Large language models are human-level prompt engineers.
\newblock \emph{arXiv preprint arXiv:2211.01910}.

\end{thebibliography}
